\documentclass[10pt,a4paper]{article}

\usepackage[top=0.90in, bottom=0.88in, left=0.94in, right=0.94in, headheight=22pt, headsep=16pt, footskip=26pt]{geometry}
\ifdefined\XeTeXversion\else\usepackage[utf8]{inputenc}\fi
\usepackage[T1]{fontenc}
\usepackage{mathpazo} 
\usepackage[scaled=0.88]{helvet}
\usepackage[scaled=0.85]{beramono}
\usepackage{microtype}
\usepackage{amsmath,amssymb,amsthm}
\usepackage{mathtools}
\usepackage{algorithm}
\usepackage{algpseudocode}

\usepackage{booktabs}
\usepackage{multirow}
\usepackage{array}
\usepackage{tabularx}
\usepackage{xcolor}
\usepackage{colortbl}
\usepackage{tcolorbox}
\tcbuselibrary{skins,breakable}
\usepackage{fancyhdr}
\usepackage{titlesec}
\usepackage{enumitem}
\usepackage{caption}
\usepackage{subcaption}
\usepackage{graphicx}
\usepackage[hyphens]{url}
\usepackage{hyperref}
\usepackage{natbib}

\definecolor{wtnavy}{RGB}{18,52,96}
\definecolor{wtblue}{RGB}{31,105,178}
\definecolor{wtteal}{RGB}{14,138,138}
\definecolor{wtred}{RGB}{185,49,49}
\definecolor{wtamber}{RGB}{204,121,0}
\definecolor{wtgray}{RGB}{92,102,112}
\definecolor{wtbg}{RGB}{246,248,252}
\definecolor{wtborder}{RGB}{210,220,234}

\hypersetup{
  colorlinks=true,
  linkcolor=wtnavy,
  citecolor=wtteal,
  urlcolor=wtblue,
  pdftitle={WeTrain: Decoupling an Agent-Native Training Control Plane from Heterogeneous Execution Engines},
  pdfauthor={Xu Lin}
}

\renewcommand{\headrulewidth}{0.4pt}
\renewcommand{\headrule}{\hbox to\headwidth{\color{wtborder}\leaders\hrule height \headrulewidth\hfill}}

\titleformat{\section}{\Large\bfseries\color{wtnavy}}{\thesection}{0.75em}{}[\vspace{-2pt}\color{wtborder}\titlerule]
\titleformat{\subsection}{\large\bfseries\color{wtnavy}}{\thesubsection}{0.65em}{}
\titleformat{\subsubsection}{\normalsize\bfseries\color{wtgray}}{\thesubsubsection}{0.55em}{}
\titlespacing*{\section}{0pt}{22pt plus 5pt minus 3pt}{10pt plus 2pt}
\titlespacing*{\subsection}{0pt}{16pt plus 3pt minus 2pt}{6.5pt plus 1.5pt}
\titlespacing*{\paragraph}{0pt}{7.5pt plus 2pt minus 1pt}{0.65em}

\newtheoremstyle{wtthm}{11pt}{11pt}{\itshape}{0pt}{\bfseries\color{wtnavy}}{.}{0.6em}{}
\theoremstyle{wtthm}
\newtheorem{proposition}{Proposition}
\newtheorem{lemma}{Lemma}
\newtheorem{observation}{Observation}

\setlist{itemsep=3.6pt, topsep=4.8pt, parsep=0.9pt, leftmargin=1.6em}

\newcommand{\code}[1]{\texttt{\footnotesize #1}}

\begin{document}

\thispagestyle{empty}
\vspace*{0.0em}
\begin{center}
  {\color{wtnavy}\rule{\textwidth}{1.8pt}}\\[0.65em]
  {\LARGE\bfseries\color{wtnavy} WeTrain: Decoupling an Agent-Native Training\\[0.30em]
  Control Plane from Heterogeneous Execution Engines}\\[0.8em]
  {\color{wtborder}\rule{\textwidth}{0.7pt}}\\[1.05em]
  {\large\bfseries Xu Lin}\\[0.35em]
  {\normalsize\color{wtgray} Independent Researcher \quad $\cdot$ \quad \href{mailto:islinxu@163.com}{islinxu@163.com}}\\[0.55em]
  {\small
    \textbf{Project} \quad \url{https://github.com/isLinXu/WeTrain} \qquad $\cdot$ \qquad \textbf{Run index} \quad Appendix~\ref{app:swanlab}

  }
\end{center}
\vspace{0.75em}

\begin{tcolorbox}[
  colback=wtbg,
  colframe=wtborder,
  arc=3pt,
  boxrule=0.5pt,
  borderline west={3.0pt}{0pt}{wtnavy},
  left=15pt, right=14pt, top=11pt, bottom=11pt,
  before skip=2pt, after skip=4pt
]
{\normalsize\linespread{1.10}\selectfont
\setlength{\parskip}{5pt}\noindent\textbf{\color{wtnavy}Abstract.}\;
Training agents can recommend a learning-rate change or flag a corrupted gradient, but the trainer determines when a decision takes effect. If one worker skips an update while its peers proceed, replicas diverge. If a controller restores only model weights after a faulty step, optimizer moments may retain the error. We ask which guarantees an external controller can provide when the training framework owns the loop, optimizer, and checkpoints.

We present WeTrain, a control plane that separates agent proposals from policy checks and execution. Adapters expose observations and declare which interventions the host can enforce. Before an optimizer step, workers can agree on a single veto. When all workers honor the veto, they skip the same update and preserve their pre-step optimizer state. Whether the policy improves training is a separate question.

We evaluate a shared contract across 19 adapter targets, including 12 tested with proxy workloads. In two-GPU TRL experiments, independent gates disagreed on all three injected data-parallel faults. A shared decision reduced the maximum final parameter difference from $4.61\times10^{-5}$ to zero. On three clean sharded runs, the gate rejected none of 180 steps, yet mean greedy accuracy was 2.60 percentage points lower than the baseline.

We test recovery policies in 72 supervised fine-tuning runs. At an excessive initial learning rate, strict limits blocked all 19 proposed changes. Allowing gradual recovery raised mean accuracy from 2.67\% to 10.83\%, below the 13.83\% achieved by a plateau rule. On 64 held-out MATH-500 problems, curriculum routing improved Qwen3.5-4B accuracy over GRPO by 5.99 percentage points on average after eight steps. Only two of three seeds favored routing. Our results distinguish reliable enforcement from improvements in model quality.
}
\end{tcolorbox}

\vspace{0.65em}
{\color{wtnavy}\bfseries What the controls establish}\par
\begingroup
\small
\renewcommand{\arraystretch}{1.14}
\begin{tabularx}{\textwidth}{@{}p{0.215\textwidth}X@{}}
\toprule
\textbf{Controlled test} & \textbf{Result and interpretation}\\
\midrule
AdamW state & Vetoing the faulty update yielded 79.61\% accuracy versus 31.95\% for weight-only rollback. A local loss-ratio check also reached 79.61\%.\\
\addlinespace[3pt]
Two-process Gloo & A one-flag reduction matched all 1,008 gate decisions at 105 versus 438~$\mu$s median latency. The full gate also identified ranks with non-finite inputs.\\
\addlinespace[3pt]
Agent proposals & The MCP server accepted 25 valid learning rates and rejected 75 violations. The experiment tested enforcement with scripted proposals.\\
\bottomrule
\end{tabularx}
\endgroup
\clearpage

\section{Introduction}
\label{sec:intro}

Suppose one worker detects a corrupted gradient immediately before an optimizer update. If that worker alone skips the update, it protects its own optimizer state while breaking agreement with its peers. A controller needs both a decision rule and a way to enforce that decision at the correct point in every worker's loop.

This problem spans imperative PyTorch loops (HF Accelerate~\citep{accelerate2022}, TorchTune~\citep{torchtune2024}, Axolotl~\citep{axolotl2023}, Diffusers~\citep{diffusers2022}, LeRobot~\citep{lerobot2024}), distributed multi-GPU engines (Megatron-LM~\citep{shoeybi2019megatron}, DeepSpeed/ZeRO~\citep{rajbhandari2020zero}, TorchTitan~\citep{liang2024torchtitan}, Ray Train on Ray~\citep{moritz2018ray}), functional non-PyTorch runtimes (\code{mlx-lm} on MLX~\citep{mlx2023}, JAX/Tunix~\citep{tunix2025}), and local or remote RL systems (PyTRIO~\citep{pytrio2025}, Twinkle and Tinker~\citep{twinkle2025,tinker2025}, veRL~\citep{sheng2025hybridflow}, OpenRLHF~\citep{hu2024openrlhf}, TRL~\citep{vonwerra2020trl}, AReaL~\citep{fu2025areal}, slime~\citep{slime2025}). These citations identify the underlying systems. Our tests concern the adapter paths listed in Appendix~\ref{app:matrix}.

Three difficulties recur across these architectures:
\begin{enumerate}
  \item \textbf{Optimizer state and rank divergence.} A check that runs after the optimizer step can detect a fault too late. In AdamW~\citep{loshchilov2019adamw}, restoring weights alone leaves the anomalous gradient's contribution in both moment buffers. Conversely, if only the worker that detects a local fault skips the update, replicas can diverge even when detection is correct.
  \item \textbf{Duplicated control logic.} A learning-rate bound, a pre-step check, and a replay rule each require access to different host signals. Reimplementing each policy for every trainer makes it difficult to determine whether the same proposal has the same effect after migration.
  \item \textbf{Rollout allocation.} In reasoning tasks with verifiable rewards~\citep{shao2024deepseekmath,guo2025deepseekr1,team2025kimi}, a group with identical rewards yields no centered reward signal. In our single-seed GRPO baselines, 50.0\%--85.4\% of groups were degenerate (Table~\ref{tab:qwen35}). Dynamic sampling~\citep{yu2025dapo} replaces such groups at additional sampling cost.
\end{enumerate}

\begin{figure}[t]
\centering
\includegraphics[width=0.95\textwidth]{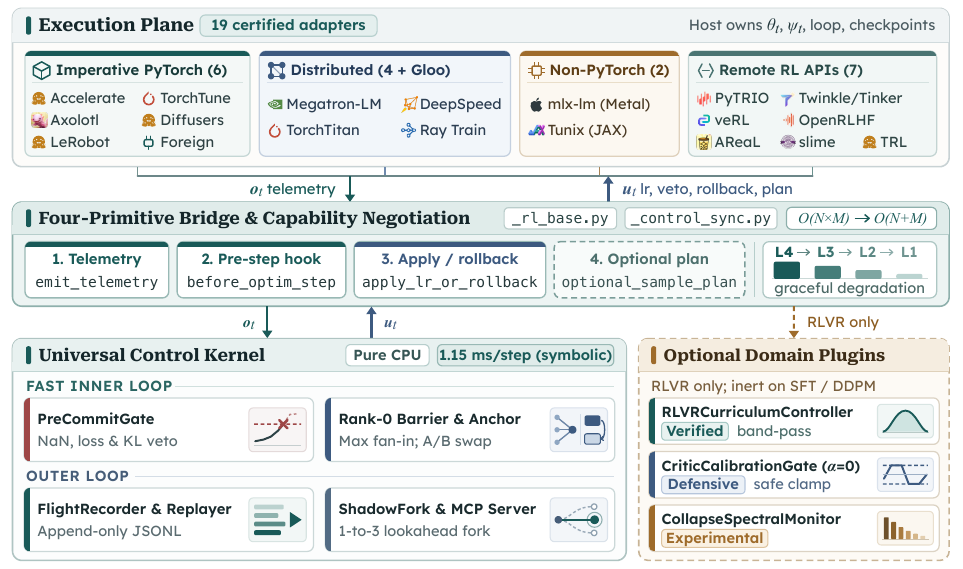}
\caption{Two-tier architecture of WeTrain. Four execution paradigms (19 certified adapters: 4 live, 3 cross-modality, and 12 proxy, plus \code{Torch Gloo/DDP} as a barrier runtime; TRL also evaluated on 2$\times$A800 NCCL in Table~\ref{tab:trl_nccl}) connect through a four-primitive bridge and L4$\to$L1 degradation gate to the CPU-only Universal Control Kernel (1.15~ms/step symbolic) and opt-in RLVR plugins (inactive on SFT and DDPM).}
\label{fig:hero}
\end{figure}

We ask which decisions can be shared across engines and which must remain with the host. Inspired by the separation between data and control planes in networking, WeTrain factors control logic into a standalone, agent-native layer (Figure~\ref{fig:hero}) comprising two tiers:
\begin{itemize}
  \item \textbf{Control kernel.} A model- and loss-agnostic layer providing telemetry collection, pre-commit gating with a rank-0 decision broadcast, Ping-Pong anchor rollback, bounded learning-rate updates, append-only flight logs with offline replay, counterfactual branch forking, and an MCP server.
  \item \textbf{Optional domain plugins.} RLVR-specific modules, namely \code{RLVR\allowbreak CurriculumController}, \code{Critic\allowbreak CalibrationGate}, and \code{Collapse\allowbreak SpectralMonitor}, which activate only when the host provides verifiable rewards and grouped rollouts. Under supervised fine-tuning (SFT) or diffusion denoising, they remain inactive so the host retains its native scheduler.
\end{itemize}
We call the interface \emph{agent-native} because an external controller can read telemetry, propose actions, and inspect decisions without owning the training loop. Prior work supports bounded interventions by language models~\citep{rao2026manager} and optimizer-level skipping~\citep{olmoskip}. Our contribution is a shared contract for implementing and testing these decisions across hosts, with explicit limits on when the host can enforce them.

\paragraph{Scope and Contributions.}
We separate the mechanisms that authorize and record an intervention from the policies that propose it. We evaluate this design at four levels.
\begin{itemize}
  \item \textbf{Bridge design (\S\ref{sec:formulation}--\S\ref{sec:arch}).} We specify what a veto preserves, when a scalar reduction suffices, and when rate limits exclude every proposed change. The contract distinguishes observation, vetoes, authorized changes, and optional rollout planning.
  \item \textbf{Adapter conformance (\S\ref{sec:universality}, Appendix~\ref{app:matrix}).} We evaluate 19 adapters against L1--L4 contracts covering observation, learning-rate bounds, rollback, and memory. Twelve adapters are validated on compact GPU proxy models to verify contract semantics rather than cluster-scale throughput.
  \item \textbf{Live kernel and outer-loop evaluation (\S\ref{sec:safety}--\S\ref{sec:overhead}).} We test five live runtimes plus 2$\times$A800 NCCL TRL \code{GRPOTrainer} (FSDP2/DDP, 17 attempts), compare against skip-bad-step and uncoordinated-veto baselines, measure symbolic control latency (1.15~ms/step) separately from preview-KL and I/O costs, and evaluate a 72-run study of rule-based and LLM controllers, including a \code{Qwen2.5-7B-Instruct} agent with MCP governance.
  \item \textbf{RLVR evaluation (\S\ref{sec:rlvr_eff}--\S\ref{sec:rlvr_main}, Appendix~\ref{app:swanlab}).} We evaluate five single-seed \code{Qwen3.5-4B} benchmarks, a 3-seed held-out \code{MATH-500} comparison, a 3-seed held-out \code{Qwen4-35B-A3B} MoE study, and a dense \code{Qwen3.8-27B} comparison that varies both architecture and scale.
\end{itemize}

\section{Problem Formulation and Analytical Foundations}
\label{sec:formulation}

Consider an external training engine updating parameters $\theta_t \in \mathbb{R}^d$ and optimizer state $\psi_t = (m_t, v_t)$ over steps $t = 1, \dots, T$. Without altering the distributed compute graph, a control plane $\mathcal{C}$ ingests telemetry
\begin{equation}
  o_t = \bigl(\underbrace{\mathcal{L}_t, \|\nabla_t\|, \mathrm{KL}_t^{\mathrm{opt}}}_{\text{core}},\; \underbrace{\{y_{i,k}, r_{i,k}\}^{\mathrm{opt}}}_{\text{RLVR plugin}}\bigr)
\end{equation}
and emits a factored control tuple:
\begin{equation}
  u_t = \bigl(\underbrace{\mathrm{commit}_t \in \{0,1\},\; \eta_t \in [\eta_{\min}, \eta_{\max}]}_{\text{Control kernel}},\; \underbrace{\mathcal{B}_t = \{(p_j, G_j)\}_{j=1}^B,\; \alpha \in [0, \alpha_{\max}]}_{\text{Optional RLVR plugins}}\bigr).
\end{equation}
Equation~(2) describes ordinary in-range operation. If the host supplies no grouped rewards, the controller omits $(\mathcal{B}_t,\alpha)$. A host without a pre-update hook can report an anomaly but cannot veto the completed step. A host with write access applies only the actions it supports. We study recovery from an initially out-of-range learning rate separately in \S\ref{sec:overhead}.

\begin{proposition}[Feasible learning-rate changes]
Given a current rate $x>0$, limits $0<l\le u$, and change factor $r>1$, the admissible set $[l,u]\cap[x/r,rx]$ is nonempty if and only if $l/r\le x\le ru$.
\end{proposition}
\noindent\emph{Proof.} The intervals overlap precisely when $l\le rx$ and $x/r\le u$. For $x>ru$, even the largest permitted decrease ends above $u$. If the absolute limit is temporarily relaxed, iterating $x'=\max(u,x/r)$ reaches $u$ after $\lceil\log_r(x/u)\rceil$ maximal decreases, since after $k$ such moves the rate is $\max(u,x/r^k)$. Holds and smaller changes may delay recovery.\hfill$\square$

If the ceiling is inviolable, the host must pause or obtain separate authorization. The experimental client in \S\ref{sec:overhead} permits intermediate values outside the interval.

\begin{observation}[State Preservation of Pre-Commit Gating under AdamW]
\label{prop:precommit}
Let $(\theta_{t-1}, m_{t-1}, v_{t-1})$ denote a validated state under AdamW~\citep{loshchilov2019adamw} with decay rates $(\beta_1, \beta_2)$ and step counter $t-1$. Suppose step $t$ produces an anomalous gradient $g_{\mathrm{tox}}$ with $\|g_{\mathrm{tox}}\| \gg \|g_{\mathrm{clean}}\|$ (after gradient accumulation completes).
(a) If the host applies the update and restores only $\theta_{t-1}$, the first moment after the next healthy gradient $g_{t+1}$ is $\beta_1^2m_{t-1}+\beta_1(1-\beta_1)g_{\mathrm{tox}}+(1-\beta_1)g_{t+1}$. The second moment similarly retains $\beta_2(1-\beta_2)g_{\mathrm{tox}}^2$ elementwise. Restoring the parameters alone cannot remove these contributions. Restoring an earlier optimizer checkpoint and replaying intervening updates is one alternative. CheckFreq studies how to reduce checkpointing cost~\citep{mohan2021checkfreq}.
(b) If a veto discards the gradients before the optimizer mutates any state and the host skips the entire AdamW update, the parameters, both moments, and the optimizer's step counter remain unchanged.
\end{observation}
\noindent\emph{Proof.} Substitute the two gradients successively into the AdamW moment recurrences. A skipped update applies the identity map to the optimizer state. This statement excludes scheduler, data-loader, and random-number state, which the host may advance independently.\hfill$\square$

\begin{lemma}[Bounded token weights]
\label{prop:surprisal}
For $\epsilon>0$ and any nonempty trajectory with finite surprisals, consider $y_i = (y_{i,1}, \dots, y_{i,L})$ with sequence advantage $A_i^{\mathrm{GRPO}} \neq 0$ and per-token surprisal $s_{i,t} = -\log \pi_{\mathrm{old}}(y_{i,t} \mid x, y_{i,<t}) \ge 0$. Define raw weights $\tilde{w}_{i,t} = 1 + \gamma_s \cdot \mathrm{clip}\!\bigl((s_{i,t}-\mu_i)/(\sigma_i+\epsilon), -1, 1\bigr)$ (where $\mu_i, \sigma_i$ are the mean and standard deviation of token surprisal over trajectory $y_i$) for modulation strength $\gamma_s \in [0, 1)$ and normalized weights $w_{i,t} = \tilde{w}_{i,t} / \bigl(\frac{1}{L}\sum_{\tau=1}^L \tilde{w}_{i,\tau}\bigr)$. Then:
(i) $w_{i,t} \in \bigl[\frac{1-\gamma_s}{1+\gamma_s}, \frac{1+\gamma_s}{1-\gamma_s}\bigr] \subset (0, \infty)$ for all $t$, so $\mathrm{sign}(A_i^{\mathrm{GRPO}} w_{i,t}) = \mathrm{sign}(A_i^{\mathrm{GRPO}})$ everywhere; and
(ii) $\frac{1}{L}\sum_{t=1}^L A_i^{\mathrm{GRPO}} w_{i,t} = A_i^{\mathrm{GRPO}}$, preserving exact sequence-level mean advantage magnitude regardless of response length $L$.
\end{lemma}
\noindent\emph{Proof.} Since $\gamma_s \in [0, 1)$, $\tilde{w}_{i,t} \in [1-\gamma_s, 1+\gamma_s] \subset (0,\infty)$, implying the mean $\bar{\tilde{w}}_i \in [1-\gamma_s, 1+\gamma_s]$ and yielding both bounds in (i). Linearity of summation gives $\frac{1}{L}\sum_t A_i^{\mathrm{GRPO}} (\tilde{w}_{i,t}/\bar{\tilde{w}}_i) = A_i^{\mathrm{GRPO}}$. \hfill$\square$
\noindent\emph{Interpretation.} Mean preservation does not extend to a weighted sum of token gradients unless the deviations $w_{i,t}-1$ cancel against the token score vectors. The reweighted estimator can therefore differ from uniform GRPO. The lemma precedes batch normalization and critic blending. The implementation floors the weight denominator at $10^{-6}$, inactive at both tested strengths.

\begin{proposition}[Two-fold attention cost with prefix reuse]
\label{prop:icvl}
Split $G\ge2$ trajectory indices into two folds differing in size by at most one. Construct each fold's reference prefix using at most $k\le\lceil G/2\rceil$ trajectories from the opposite fold, capped by its size. No index occurs in its own reference set. With trajectory lengths at most $L$, fixed model width, and prefix reuse within folds, attention work is $O(2k^2L^2+G(k+1)L^2)$, omitting the common prompt.
\end{proposition}
\noindent\emph{Proof.} Two prefixes cost $O(2(kL)^2)$. Each continuation attends to its prefix and itself at cost $O(kL^2+L^2)$. Summing gives the bound. Computing each concatenation independently costs $O(G(k+1)^2L^2)$. Disjoint indices do not rule out duplicate text. We reused strings and did not measure server-side caching.\hfill$\square$
\section{Bridge Protocol and Control Plane}
\label{sec:arch}

Figure~\ref{fig:hero} illustrates the architecture of WeTrain. In this section we describe the adapter contract (\S\ref{sec:bridge}), the core control kernel (\S\ref{sec:kernel}), and the optional RLVR plugins (\S\ref{sec:credit}).

\subsection{Adapter Contract and Execution Models}
\label{sec:bridge}

\paragraph{Four Execution Models.}
The 19 adapters fall into four execution categories: local imperative PyTorch loops, distributed parallel engines, non-PyTorch functional runtimes, and local or remote RL systems (Table~\ref{tab:paradigms}). Because every symbolic check in the kernel executes on CPU over scalar and dictionary telemetry without PyTorch tensor dependencies, the same control logic applies when parameters reside in Metal or JAX arrays or behind a remote HTTP interface (the Tunix adapter is contract-validated on a PyTorch proxy; Appendix~\ref{app:matrix}).

\begin{table}[htbp]
\centering
\caption{Nineteen WeTrain adapters (4 live, 3 cross-modality, 12 proxy) grouped by execution paradigm, plus \code{Torch Gloo/DDP} as the fifth live barrier runtime. LOC measured under \code{src/wetrain/integrations/} (\code{origin/main}, commit \code{73bab07}).}
\label{tab:paradigms}
\renewcommand{\arraystretch}{1.28}
\setlength{\tabcolsep}{7pt}
\resizebox{\textwidth}{!}{%
\begin{tabular}{@{}>{\raggedright\arraybackslash}p{0.165\textwidth} >{\raggedright\arraybackslash}p{0.24\textwidth} >{\raggedright\arraybackslash}p{0.255\textwidth} >{\raggedright\arraybackslash}p{0.30\textwidth}@{}}
\toprule
\textbf{Execution Paradigm} & \textbf{Adapter Targets (LOC)} & \textbf{Heterogeneity Challenge} & \textbf{WeTrain Unified Abstraction} \\
\midrule
1. Local Imperative PyTorch Loops &
Accelerate (136), TorchTune (83), Axolotl (48), Diffusers (92), LeRobot (91), Foreign (543) &
Custom training loops and incompatible callback signatures &
Thin hook between \code{backward} and \code{optim\_step}; shared \code{\_control\_sync.py} (140 LOC) \\
\addlinespace[2pt]
2. Distributed Multi-GPU / Parallel &
Megatron-LM (80), DeepSpeed (109), TorchTitan (122), Ray Train (101); \textit{+ Torch Gloo/DDP (barrier runtime)} &
Independent per-rank vetoes diverge weights and AdamW states &
\code{DistributedPreCommitBarrier}: Rank-0 risk reduction (\code{max}) + broadcast veto \\
\addlinespace[2pt]
3. Non-PyTorch Functional Runtimes &
Apple \code{mlx-lm} (181, Metal), Tunix (91, JAX) &
No PyTorch Tensor/Optimizer; functional updates and device arrays &
CPU-only symbolic kernel communicating via scalar/dict telemetry \\
\addlinespace[2pt]
4. RL Trainers and Remote APIs &
PyTRIO (504), Twinkle/Tinker (319), veRL (95), OpenRLHF (83), AReaL (91), slime (92), TRL (152) &
Different access to gradients, rollout workers, and remote weights &
Handle-level remote anchors in API bridges; shared \code{\_rl\_base.py} (183 LOC) \\
\bottomrule
\end{tabular}%
}
\end{table}

\paragraph{Four-Primitive Adapter Contract and Capability Negotiation.}
The following pseudocode separates pre-update checks from observation and host actions. The fourth primitive applies only to hosts with grouped rewards. The host must preserve non-finite inputs and skip the entire update on veto.

\begin{tcolorbox}[colback=wtbg, colframe=wtborder, arc=3pt, boxrule=0.5pt, borderline west={2.6pt}{0pt}{wtteal}, colbacktitle=wtnavy!8, coltitle=wtnavy, fonttitle=\small\bfseries, toptitle=5pt, bottomtitle=4.5pt, left=13pt, right=13pt, top=9pt, bottom=9pt, before skip=6pt, after skip=8pt, title={Host integration pseudocode}]
\scriptsize
\begin{verbatim}
class CustomFrameworkAdapter(BaseRLControlAdapter):
    METRIC_ALIASES = {"train/kl": "actor/kl", "train/loss": "loss"}  # Metric alias map
    def emit_telemetry(self, step, raw_metrics, rollout_texts=None): # 1. Observe (L1)
        return self.observe_step(step=step, metrics=self._norm(raw_metrics), texts=rollout_texts)
    def before_optim_step(self, step, raw_metrics):                  # 2. Pre-commit veto (L3)
        return self.barrier.evaluate_synchronized(step=step, local_metrics=raw_metrics)
    def apply_lr_or_rollback(self, decision, lr_getter, lr_setter):  # 3. Governed action (L2/L3)
        if not decision.commit and decision.should_rollback: self.restore_anchor(decision.safe_anchor_path)
        if self.lr_write_authorized: self.sync_bounded_lr(lr_getter, lr_setter)
    def optional_sample_plan(self, pool, batch_size):                # 4. Optional RLVR plugin
        return self.curriculum.select_batch(pool, batch_size) if self.has_verifiable_rewards else None
\end{verbatim}
\end{tcolorbox}

The contract defines four certification levels with graceful degradation. Level~L1 requires passive observation without altering learning rates or halting training. Level~L2 enforces bounded learning-rate writes under the intervention policy.

Level~L3 tests pre-commit gating before the optimizer step and anchor restoration, while Level~L4 adds outer-loop model selection backed by experiment memory. Table~\ref{tab:degrade} lists possible fallbacks. Each requires explicit host support. The certification harness uses simulated clients and shared checks, including a common outer-loop test. At revision \code{73bab07}, the doctor command returned L4 for all 19 targets. This result applies to the harness.

\begin{table}[t]
\centering
\caption{Possible host configurations. Available actions depend on the hooks and permissions supplied by the host.}
\label{tab:degrade}
\small
\renewcommand{\arraystretch}{1.26}
\setlength{\tabcolsep}{7pt}
\resizebox{\textwidth}{!}{%
\begin{tabular}{@{}l c c c l@{}}
\toprule
\textbf{Missing Host Capability} & \textbf{PreCommitGate} & \textbf{LR Bound} & \textbf{Curriculum} & \textbf{Host behavior} \\
\midrule
No verifiable reward / group API (SFT, DDPM) & If supplied & Optional & Inert & Retains native host scheduler (e.g., cosine) \\
No prospective preview KL (most LLM trainers) & If supplied & Optional & Optional & Relies on loss-ratio/NaN veto; no extra fwd \\
No \code{optim\_step} veto hook (read-only API) & Disabled & Off & Inert & Passive monitoring + audit trail only \\
No collective process group (single worker) & Local gate & Optional & Optional & Bypasses Rank-0 \code{DistributedPreCommitBarrier} \\
\bottomrule
\end{tabular}%
}
\end{table}

\paragraph{Integration Cost.}
With $N$ engines and $M$ policies, a separate implementation per pair requires up to $NM$ implementations. If every policy consumes the same contract, $N$ adapters and $M$ shared policy implementations suffice. This counts components. Compatibility testing can still require $NM$ combinations, and host-specific extensions can add code.

At revision \code{73bab07}, 15 framework-specific files span 48--152 lines. The MLX integration has 181 lines and the remote bridges have 319 and 504. For Foreign we count only \code{foreign/adapter.py} (543 lines). The counts exclude helper modules, including the shared RL and synchronization files (183 and 140 lines).

\subsection{Core Kernel Components}
\label{sec:kernel}

Table~\ref{tab:maturity} lists each inner-loop component alongside its validation status so experimental probes are easy to tell apart from tested code.

\begin{table}[t]
\centering
\caption{Maturity tiers separating validated Universal Control Kernel modules from domain and experimental probes.}
\label{tab:maturity}
\small
\renewcommand{\arraystretch}{1.26}
\setlength{\tabcolsep}{7pt}
\resizebox{\textwidth}{!}{%
\begin{tabular}{@{}l l l l l@{}}
\toprule
\textbf{Architecture Tier} & \textbf{Maturity} & \textbf{Component} & \textbf{Role} & \textbf{Empirical Status} \\
\midrule
Universal Kernel & Core Verified & \code{PreCommitGate} (+ Anchor) & Pre-step veto \& rollback & Live KL spikes, F1a--F4, Gloo parity \\
Universal Kernel & Core Verified & \code{DistributedPreCommitBarrier} & Rank-0 decision broadcast & 2$\times$A800 TRL NCCL ($\max|\Delta w|=0$, Table~\ref{tab:trl_nccl}) \\
Universal Kernel & Core Verified & \code{FlightRecorder} / \code{Replayer} & Audit log \& static replay & 100\% replay parity ($0.32\,\text{ms}$) \\
\midrule
RLVR Domain Plugin & Policy study & \code{RLVRCurriculumController} & Discounted prompt scores & 4B, eight steps: $+5.99$ pp vs.\ GRPO \\
RLVR Domain Plugin & Defensive Probe & \code{CriticCalibrationGate} & Uncalibrated-critic breaker & Safe clamp ($\alpha=0$); $\alpha>0$ future work \\
RLVR Domain Plugin & Experimental Probe & \code{CollapseSpectralMonitor} & Zero-GPU entropy/loop alert & High FPR (38\%) on stochastic sampling \\
\bottomrule
\end{tabular}%
}
\end{table}

\paragraph{PreCommitGate and DistributedPreCommitBarrier.}
A host with a pre-update hook can supply a gradient norm, loss, or KL estimate to the gate. The gate checks the supplied values against enabled criteria, including non-finite values, an optional KL ceiling, and a loss-ratio threshold. The host must retain non-finite inputs, honor the veto, and implement any requested restoration. A post-step callback can only report the decision for an update that has already run.

Each worker contributes local scalar metrics. Rank~0 checks for non-finite values, takes maxima for designated risk metrics, averages other finite metrics, and broadcasts one decision. Agreement requires all ranks to participate in the same step and honor the result. This mechanism does not tolerate missing workers. In sharded training, the maximum local norm differs from the global gradient norm.

\noindent\textbf{Minimal agreement rule.} Let $g_i$ be rank $i$'s norm and $b_i$ indicate a non-finite value or $g_i>\tau$. With a shared threshold, rejecting on any non-finite input or a finite maximum above $\tau$ gives exactly $\max_i b_i$. This follows by splitting the non-finite and all-finite cases. One flag suffices for this verdict but cannot identify failing ranks or reconstruct an average. Equal verdicts preserve replica equality only when initial states and applied transitions also agree.

\paragraph{Logging, Replay, Forking, and MCP Access.}
Three outer-loop tools surround the step gate. \code{FlightRecorder} writes append-only flight traces that \code{FlightReplayer} replays on CPU in under 0.5~ms to evaluate candidate gate thresholds. \code{ShadowForkOrchestrator} runs concurrent speculative branches from a shared anchor with timeouts and promotes the surviving handle without copying weights. Finally, a 294-line JSON-RPC~2.0 stdio MCP server exposes log inspection and bounded learning-rate proposals to external agents.

\subsection{Optional RLVR Plugins}
\label{sec:credit}

When a host framework supplies verifiable group rewards, WeTrain enables three optional RLVR plugins:
\begin{itemize}[itemsep=2pt, topsep=3pt]
  \item \textbf{Curriculum routing.} Starting at $a_i=b_i=1$, after $c$ successes in $G$ trials the controller sets $a_i\leftarrow1+0.95(a_i-1)+c$ and $b_i\leftarrow1+0.95(b_i-1)+G-c$. With $p_i=a_i/(a_i+b_i)$ and $n_i$ previous groups, its default priority is $p_i(1-p_i)+0.15/\sqrt{n_i+1}$. It assigns the larger group to untried prompts or $p_i\in[0.2,0.8]$. Screening uses empirical rates in $[0.15,0.85]$, falling back to mixed groups or the full pool if necessary. Screening counts initialize the controller.
  \item \textbf{Collapse monitoring (\code{CollapseSpectralMonitor}).} Computes entropy acceleration, \code{zlib} compression ratio, and distinct-4-gram diversity on CPU. Overhead is measured in \S\ref{sec:overhead}.
  \item \textbf{Calibration-gated credit assignment.} We adapt privileged-context value estimation~\citep{manvi2026icvl} using a two-fold implementation (Proposition~\ref{prop:icvl}). Our gate uses held-out Brier score $B_{\mathrm{val}}$ and class separation $\Delta V_{\mathrm{val}} = \bar V_+-\bar V_-$.
\end{itemize}
The blending coefficient $\alpha$ is determined by:
\begin{equation}
  \label{eq:calgate}
  \alpha = \begin{cases}
    0, & \text{if } B_{\mathrm{val}} > B_{\max} \;\vee\; \Delta V_{\mathrm{val}} < \Delta V_{\min}, \\
    \alpha_{\max} \cdot \tfrac{1}{2}\!\left(\mathrm{clip}\!\left(\frac{B_{\max}-B_{\mathrm{val}}}{B_{\max}}, 0, 1\right) + \mathrm{clip}\!\left(\frac{\Delta V_{\mathrm{val}}}{0.5}, 0, 1\right)\right), & \text{otherwise,}
  \end{cases}
\end{equation}
with defaults $B_{\max}=0.22$, $\Delta V_{\min}=0.12$, and $\alpha_{\max}=0.50$. The implementation rounds the coefficient to four decimals.

Because raw Brier score depends on the base rate $p$, a predictor constant at the empirical rate achieves $B_{\mathrm{ref}}=p(1-p)\le 0.22$ whenever $p\le 0.3268$ or $p\ge 0.6732$. As shown in \S\ref{sec:universality}, future gating should therefore rely on Brier Skill Score alongside AUROC and ECE.

Indexing each trajectory as $i=(j,k)$, token advantages combine bounded surprisal-weighted GRPO with a batch-standardized critic advantage before final normalization:
\begin{equation}
  \label{eq:hybrid}
  A^{\mathrm{WeTrain}}_{i,t} = (1 - \alpha)\,\bigl(A^{\mathrm{GRPO}}_i \cdot w_{i,t}\bigr) + \alpha\,\hat{A}^{\mathrm{ICVL}}_{i,t}.
\end{equation}
Across all live 4B, dense 27B, 35B MoE, and 192-prompt Stage~1 runs reported here (\S\ref{sec:rlvr_main}), \code{Critic\allowbreak CalibrationGate} kept $\alpha=0$, so the critic contributed zero actor gradient. In the text, tables, and figures below we write WeTrain (Curr.) for $\gamma_s=0$ (curriculum and pre-commit gating) and WeTrain (Curr.+Surp.) for $\gamma_s=0.25$ (adding bounded surprisal weighting). Their archive log keys (\code{wetrain\_\allowbreak no\_surprisal} and \code{wetrain\_\allowbreak icvl\_hybrid}) appear in Appendix~\ref{app:swanlab}. Algorithm~\ref{alg:inner} summarizes the combined RLVR step loop.

\begin{algorithm}[t]
\caption{One PyTRIO curriculum step in the archived runner (schematic)}
\label{alg:inner}
\begin{algorithmic}[1]
\Require Prompt pool $\mathcal P$, actor, optional critic, gate, current rate $\eta$, and an initial anchor
\State Before training, compute $\alpha$ via Eq.~\eqref{eq:calgate} and initialize prompt statistics
\State Select prompts and group sizes using the curriculum controller
\State Sample groups, verify rewards and update discounted counts. Monitor rollout text.
\State Remove constant-reward groups. If none remain, skip the actor update.
\State Compute Eq.~\eqref{eq:hybrid} and standardize across all remaining response tokens
\State Run \code{forward\_backward\_custom} with the token-level clipped loss
\State $\code{dec} \leftarrow$ evaluate the local pre-commit gate with the reported metrics, including approximate KL
\If{\code{dec.commit}}
  \State Invoke \code{optim\_step} at the current adapter rate
  \State If requested, save the training state and register its path with the gate
\Else
  \State Omit the optimizer call. If rollback is requested and an anchor exists, reload it and reset the rejection streak.
\EndIf
\State Report metrics to the bridge for subsequent decisions and log the step in the temporary flight record
\end{algorithmic}
\end{algorithm}

\section{Experimental Protocol and Statistical Methodology}
\label{sec:setup}

Our evaluation examines five research questions spanning adapter conformance, kernel safety and overhead, and RLVR post-training:
\begin{itemize}[itemsep=1.5pt, topsep=2pt]
  \item \emph{H1 (conformance, \S\ref{sec:universality}):} whether all 19 adapters satisfy L1--L4 contracts, how threshold selection governs the FPR--TPR trade-off, and under which clean-data regimes default adaptive schedules underperform.
  \item \emph{H2 (fault safety, \S\ref{sec:safety}):} whether pre-commit gating preserves optimizer state under injected and live anomalies across execution models.
  \item \emph{H3 (overhead and observability, \S\ref{sec:overhead}):} the latency of symbolic control logic relative to preview KL, checkpoint I/O, offline replay, and MCP tool invocation.
  \item \emph{H4 (cross-domain RLVR, \S\ref{sec:rlvr_eff}):} differences in zero-variance rollout rates between the full stack and GRPO across five public benchmarks.
  \item \emph{H5 (long-CoT RLVR, \S\ref{sec:rlvr_main}):} comparative performance against GRPO, DAPO, Dr.~GRPO, and surprisal weighting on held-out MATH-500 problems with Qwen3.5-4B, together with scaling behavior on near-ceiling 35B MoE and dense 27B models.
\end{itemize}

\paragraph{Models, Hardware, and Benchmarks.}
We report service model identifiers as supplied. On the remote PyTRIO service,\footnote{Service labels recorded by the experimenters, without independent checkpoint verification, are \code{Qwen/Qwen3.5-4B}, \code{Qwen/Qwen3.8-27B}, and \code{Qwen/Qwen4-35B-A3B}.} we evaluate dense Qwen3.5-4B with rank-8 LoRA~\citep{hu2022lora} on GSM8K~\citep{cobbe2021gsm8k}, MATH-500~\citep{hendrycks2021math,lightman2023verify}, MBPP~\citep{austin2021mbpp}, HumanEval~\citep{chen2021humaneval}, and ARC-Challenge~\citep{clark2018arc}, plus a 192-prompt Stage~1 critic study.

We also test dense Qwen3.8-27B on held-out MATH-500 as a cross-architecture comparison, and sparse Qwen4-35B-A3B (3B active) paired with a 4B critic on MATH-500 and out-of-distribution checks. Local runs execute SmolLM2-135M~\citep{allal2025smollm2} on an Apple M3 Max (Metal/MPS) via MLX, 2-process Gloo distributed training, and a local Tinker-compatible HTTP server. On a 2$\times$A800-80GB node (NV8, PyTorch~2.12, TRL~1.9.0), we evaluate \code{Qwen2.5-0.5B-Instruct} under FSDP2/DDP NCCL \code{GRPOTrainer} (17 attempts) and 72 SFT runs across six arms, three of which use a local \code{Qwen2.5-7B-Instruct} controller.

\paragraph{Experimental Controls and Statistical Tests.}
Within each long-CoT session the arms share an initial actor and screened pool. GRPO and curriculum divide centered rewards by the group population standard deviation plus $10^{-6}$. Our Dr.~GRPO and DAPO variants omit that division. DAPO also makes at most one replacement pass for degenerate groups, counting the extra samples. These labels denote component comparisons. All arms drop constant-reward groups, standardize advantages across active response tokens and average the clipped token objective (ratio bounds 0.80 and 1.28). Training uses temperature 0.8 and top-$p$ 0.95. For \code{avg@2} we use 0.6 and 0.95. Seeds control Python and local PyTorch. The runner passes no explicit seed to the remote sampler.

\textbf{Splits.} The archived MATH-500 runner takes training and evaluation items from the official test split. The screening prefix contains up to 192 problems, disjoint from evaluation indices 320--383. Those 64 items are reused for intermediate evaluation and follow-ups. Held-out refers to separation from optimization prompts only. The scores measure within-benchmark adaptation.

\textbf{Estimand.} For problem $j$ in seed $s$, let $c_{js}$ count correct completions out of two. Our \code{avg@2} estimate of Pass@1 averages $c_{js}/2$ across items and seeds. For two arms set $d_j=\sum_s(c_{js}^{A}-c_{js}^{B})/(2S)$. We report $100\bar d$ in percentage points (pp). Three seeds give 384 completions per arm but only 64 paired items.
\textbf{Inference.} For accuracy in Tables~\ref{tab:longcot}A--B and~\ref{tab:ablation4b}, the two-sided test counts all sign assignments satisfying $|\sum_j \sigma_jd_j|\ge|\sum_j d_j|$. We accumulate counts of attainable integer sums after scaling by $2S$. Exactness assumes independent sign symmetry under the null. Percentile intervals resample paired items 20,000 times (NumPy default generator, seed 42). Inference conditions on the fitted models. We report nominal values and a post hoc Holm correction~\citep{holm1979} for the three 4B curriculum comparisons against trained alternatives. A separate DDPM family compares adaptive decay with three schedules. Other analyses are exploratory. ViT and DDPM tests flip paired seed differences.
\section{Empirical Results and Mechanism Analysis}
\label{sec:results}

\subsection{Adapter Conformance and Clean-Data Baselines (H1)}
\label{sec:universality}

Table~\ref{tab:universality} evaluates contract compliance and clean-data scheduling behavior across modalities. We distinguish Tier-1 live executions on local or hosted models from Tier-2 GPU proxy suites.

Tier-1 covers PyTRIO 4B, 27B dense, and 35B MoE, HF Accelerate and MLX-LM SmolLM2-135M~\citep{allal2025smollm2}, a local Tinker-compatible HTTP server, 2-process Gloo, and 2$\times$A800 TRL \code{GRPOTrainer} (FSDP2/DDP) plus the \code{Qwen2.5-7B-Instruct} outer-loop MCP study. Tier-2 covers ViT, DDPM, 6-DoF robotics, and the 12 MPS proxy adapter contracts (including TRL's local proxy row in Table~\ref{tab:all19}).

\begin{figure}[t]
\centering
\includegraphics[width=\textwidth]{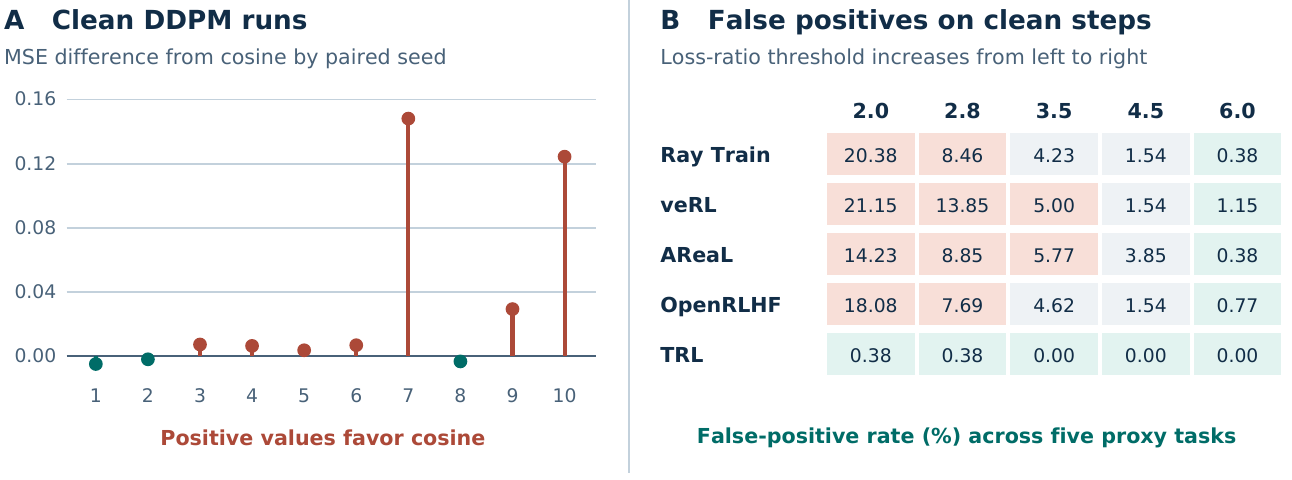}
\caption{Sensitivity to the training regime. (A) Each point compares WeTrain with cosine annealing on one DDPM seed in archive order. Two runs account for most of the mean gap. (B) False-positive rates across five proxy tasks. All thresholds detected all injected $3\times$, $5\times$, and $8\times$ spikes in this sweep.}
\label{fig:panorama}
\end{figure}

\paragraph{Clean Data and Scheduler Controls (Part~A).}
Beyond constant learning-rate baselines, we compare WeTrain against cosine annealing, plateau decay, and a stage-only ablation without surprisal weighting:
\begin{itemize}[itemsep=2pt, topsep=3pt]
  \item \emph{Supervised fine-tuning.} On a compact HF Accelerate run with SmolLM2-135M, WeTrain reduces evaluation loss by $-3.57\%$ versus a constant rate ($0.7893 \to 0.7611$).

  On cached MATH-500 SFT across three seeds and 30 steps, a constant rate yields the lowest NLL at $1.5440\pm 0.0029$, ahead of plateau decay and stage-only WeTrain (both $1.5606$), full WeTrain ($1.5631$), and cosine annealing ($1.5706$). Short, under-trained SFT thus favors a flat schedule.
  \item \emph{Vision classification.} On 12-class ViT over five seeds, full WeTrain obtains 95.52\% Top-1 and 91.51\% hard-class accuracy, ahead of cosine annealing at 95.31\% and 90.62\%, stage-only WeTrain at 94.30\% and 88.59\%, plateau decay at 93.85\% and 87.71\%, and constant rate at 93.20\% and 86.46\%. Paired hard-class differences are not statistically significant ($p=0.31\text{--}0.88$).
  \item \emph{Diffusion denoising.} Across ten matched seeds on 100-step DDPM denoising, cosine annealing has the lowest sample mean MSE at $0.6657\pm 0.0307$, compared with plateau decay ($0.6750$), constant rate ($0.6774$), and default adaptive decay ($0.6973\pm 0.0719$, raw $p=0.039$). Figure~\ref{fig:panorama}A shows the sensitivity to two seeds. The nominal $p=0.039$ becomes $0.117$ after Holm correction over three scheduler comparisons.

  Two adaptive runs decayed the learning rate prematurely and finished at MSE 0.827 and 0.810, which favors cosine on this workload.
  \item \emph{Robotics control.} On smooth 6-DoF behavioral cloning over 3 seeds, no regression is observed (0.0\%).
\end{itemize}
\begin{itemize}
  \item \textbf{Corrupted shards and spikes (Part~B).} Under injected corruption across HF Accelerate, MLX-LM, and the three-seed Tier-2 tasks, the tested paths achieved 100\% TPR and 0\% FPR. Evaluation loss drops by 15.01\% on HF Accelerate and 35.04\% on MLX-LM, ViT Top-1 improves by 40.30~pp, DDPM MSE falls by 15.27\%, and 6-DoF robotics tracking rises from 6.05\% to 96.88\% (Table~\ref{tab:universality}B).
  \item \textbf{Remaining 12 adapters (Part~C).} Table~\ref{tab:all19} in Appendix~\ref{app:matrix} evaluates the other 12 adapters on compact PyTorch GPU proxies across three seeds under $8\times$--$10\times$ spikes and three consecutive corrupted steps. All 12 achieve 100\% TPR; large recovery gaps reflect the severity of the injected fault, which depresses baseline accuracy to as low as 0.07\%. On clean short-horizon runs, 7 of 12 trail a constant learning rate by up to 0.26~pp (or 3.2--6.8\% PPL), and under this dual-regime protocol an untuned loss-ratio threshold of 2.8 yields false positives up to 17.7\% on Ray Train.
  \item \textbf{Threshold sweep.} In a separate threshold sweep (Figure~\ref{fig:panorama}B) over five seeds, raising the loss-ratio threshold from 2.8 to 6.0 preserves 100\% TPR even on $3\times$ spikes while lowering clean FPR across the five monitored adapters: Ray Train drops from 8.46\% to 0.38\%, veRL from 13.85\% to 1.15\%, AReaL from 8.85\% to 0.38\%, OpenRLHF from 7.69\% to 0.77\%, and TRL from 0.38\% to 0.00\%.
  \item \textbf{Controlled ICVL gate and BSS audit (Part~D, 5 seeds).} On a synthetic autoregressive task ($L=8$ binary steps, $G=8$, 4,480 zero-leakage checks), the calibration gate held $\alpha=0.0$ in both sparse and balanced regimes. It also rejected artificially flipped-label critics in all 10 runs (5 seeds $\times$ 2 regimes), preventing mean drops of 4.69~pp (sparse) and 8.13~pp (balanced, $p=0.125$, n.s.; the minimum attainable $p$ at $n=5$ is $0.0625$), and exceeding Dr.~GRPO by 7.19 and 2.81~pp.

  This controlled test clarifies why a raw Brier threshold of $B_{\max}=0.22$ is insufficient under class imbalance. In the sparse regime (positive rate $\pi=0.1414$), a constant predictor achieves $B_{\mathrm{ref}}=0.1212 \le 0.22$, yet the observed critic ($B=0.1305$) has negative skill ($\mathrm{BSS}=-0.0767$). The balanced regime likewise yields negative skill ($B=0.2758$ vs.\ $B_{\mathrm{ref}}=0.2344$, $\mathrm{BSS}=-0.1768$). Future tests could compare positive Brier skill, AUROC and calibration error as additional gate criteria.
\end{itemize}

\begin{table}[t]
\centering
\caption{Cross-framework, cross-model, and cross-modality summary. Part~A lists clean-data runs (baseline on the left, WeTrain on the right; DDPM $n=10$ shows the cosine boundary, \S\ref{sec:universality}). Part~B lists fault-resilience runs (3-seed $\text{mean}\pm\text{std}$ for ViT, Diffusion, and Robotics proxies on Apple M3 Max GPU).}
\label{tab:universality}
\renewcommand{\arraystretch}{1.24}
\setlength{\tabcolsep}{6.5pt}
\resizebox{\textwidth}{!}{%
\begin{tabular}{l l l c c c}
\toprule
\textbf{Framework / Adapter} & \textbf{Model Architecture} & \textbf{Task \& Modality} & \textbf{Bare / Strong Baseline} & \textbf{WeTrain Governed} & \textbf{Net Quality Gain} \\
\midrule
\multicolumn{6}{l}{\textit{Part A: 100\% Clean Data, Zero Injected Faults}} \\
PyTRIO (\code{pytrio}) & \code{Qwen3.5-4B} (3s held-out) & MATH-500 \code{avg@2} (384 samples, 8 steps) & $67.45\%$ (GRPO) & $\mathbf{73.44\%}$ (Curr.) & $\mathbf{+5.99\text{ pp}}$ ($p=0.00081$) \\
PyTRIO (\code{pytrio}) & \code{Qwen4-35B-A3B} (3s held-out) & MATH-500 \code{avg@2} (\code{1e-5}) & $84.64\pm 3.93\%$ (GRPO) & $84.11\pm 0.45\%$ (Curr.) & $-0.52\text{ pp}$ ($p=0.8563$) \\
PyTRIO (\code{pytrio}) & \code{Qwen3.5-4B} (1s expl.) & MATH-500 / GSM8K / HE (384-tok) & $25.0\% / 84.4\% / 60.0\%$ & $45.8\% / 87.5\% / 65.0\%$ & $+20.8 / +3.1 / +5.0\text{ pp}$ (1s) \\
HF \code{Accelerate} (\code{accelerate}) & \code{SmolLM2-135M} & Compact SFT (16/6) & Loss $0.7893$ (const) & Loss $0.7611$ (PPL $2.14$) & $-3.57\%$ Eval Loss \\
PyTorch LM (\code{foreign}) & \code{SmolLM2-135M} & Real MATH-500 SFT (3s) & Const $1.544$ / Cos $1.571$ & NLL $1.563$ (PPL $4.77$) & $+0.019$ (const) / $-0.008$ (cos) \\
PyTorch Vision (\code{foreign}) & Vision Transformer (ViT) & 12-Class Vision (5s) & Cos $95.31\%$ (H $90.62\%$) & $95.52\%$ (H $91.51\%$) & $+0.21\text{ pp}$ ($+0.89\text{ pp}$ H, n.s.) \\
Diffusers (\code{diffusers}) & DDPM 100-Step Denoiser & Clean Diffusion (10s) & Cos $0.6657\pm 0.0307$ & MSE $0.6973\pm 0.0719$ & $+4.75\%$ MSE (Holm $p=.117$) \\
LeRobot (\code{lerobot}) & 6-DoF Action-Chunk Policy & Clean Robotics BC (3s) & MSE $0.0714$ / SR $41.08\%$ & MSE $0.0714$ / SR $41.08\%$ & $0.0\%$ (no regression) \\
\midrule
\multicolumn{6}{l}{\textit{Part B: Fault-Resilient Protection Under Corrupted Shards / Spikes (All 100\% TPR, 0\% FPR)}} \\
HF \code{Accelerate} (\code{accelerate}) & \code{SmolLM2-135M} & Causal LM SFT (MPS) & Loss $1.3628$ (PPL $3.91$) & Loss $1.1583$ (PPL $3.18$) & $-15.01\%$ Eval Loss \\
Apple \code{MLX-LM} (\code{mlx\_lm}) & \code{SmolLM2-135M} LoRA & Causal LM LoRA (Metal) & Loss $1.0703$ ($6.19\,\text{s}$) & Loss $0.6953$ ($4.00\,\text{s}$) & $-35.04\%$ Eval Loss \\
PyTorch Vision (\code{bridge}) & Vision Transformer (ViT) & 8-Class RGB Vision (3s) & Acc $59.44 \pm 12.31\%$ & Acc $99.74 \pm 0.45\%$ & $+40.30\text{ pp}$ Top-1 Acc \\
Diffusers (\code{diffusers}) & DDPM 100-Step Denoiser & Diffusion Spike (3s) & MSE $1.0847 \pm 0.0637$ & MSE $0.9191 \pm 0.0354$ & $-15.27\%$ Denoising MSE \\
LeRobot (\code{lerobot}) & 6-DoF Action-Chunk Policy & Corrupted Teleop (3s) & SR $6.05 \pm 1.47\%$ & SR $96.88 \pm 1.19\%$ & $+90.82\text{ pp}$ Success Rate \\
\bottomrule
\end{tabular}%
}
\end{table}

\subsection{Pre-Commit Safety Under Injected and Live Faults (H2)}
\label{sec:safety}

\begin{figure}[t]
\centering
\includegraphics[width=\textwidth]{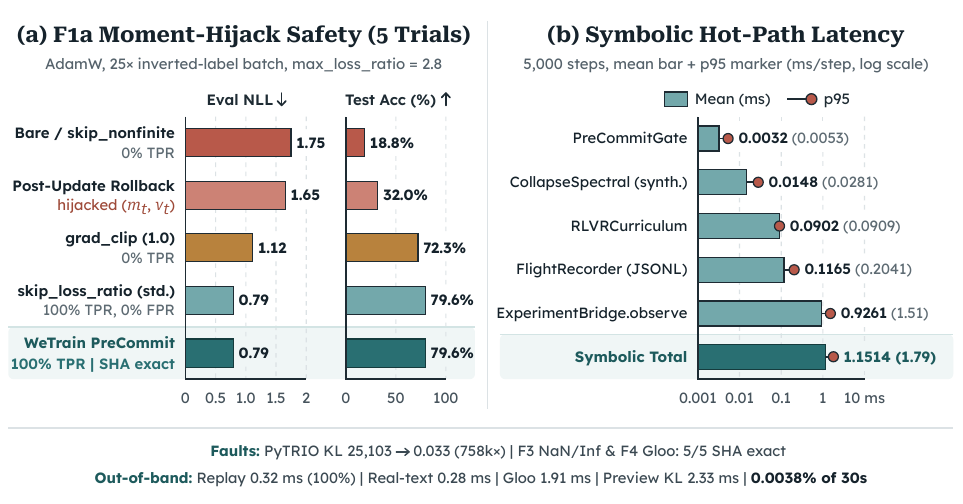}
\caption{Pre-commit safety and symbolic hot-path latency. (a) F1a directional moment-hijack test (5 trials, AdamW, forward KL, \code{max\_loss\_ratio=2.8}): weight-only Post-Update Rollback drops to 32.0\% Acc (NLL 1.65) because of polluted $(m_t,v_t)$, whereas \code{PreCommitGate} keeps 79.6\% Acc (NLL 0.79, $-54.7\%$ vs.\ Bare), matching \code{skip\_loss\_ratio} while adding SHA verification and audit logs. (b) 5,000-step symbolic hot-path latency averages 1.1514~ms/step (0.0038\% of a 30~s RLVR step; red dot marks $p_{95}$). Out-of-band costs are detailed in Table~\ref{tab:overhead}.}
\label{fig:safety}
\end{figure}

Table~\ref{tab:safety} and Figure~\ref{fig:safety} summarize the fault suite. In the five-trial AdamW tests we use forward categorical KL and state hashes where applicable. The skip rules are our experimental controls.
\begin{itemize}
  \item \textbf{F1a: directional moment hijack (5 trials).} Steps~4 and~8 inject a $25\times$ inverted-label batch whose single-step KL appears small ($\approx 0.0095$) yet biases AdamW's first moment $m_t$. Bare training and non-finite skipping both fall to 18.83\% accuracy, and gradient clipping at 1.0 reaches 72.34\%. Parameter-only rollback uses the same loss-ratio trigger (plus a post-update KL check) yet drops to 31.95\% because $(m_t, v_t)$ remain contaminated (Observation~\ref{prop:precommit}a). Skipping prior to stepping---via either loss-ratio skipping or pre-commit gating---retains 79.61\% accuracy and exact $(\theta, m, v, t)$ hashes.
  \item \textbf{F1b: 20$\times$ LR surge (5 trials).} Transient $20\times$ learning-rate spikes raise forward KL to 4.35--5.75 without a preceding loss jump, so baseline triggers miss them (44.92--48.67\% accuracy, 0\% TPR). With a lookahead KL signal, pre-commit gating limits applied KL to 0.0235 and keeps 79.61\% accuracy; parameter-only rollback, which detects the surge through its post-update KL check, survives unflipped magnitude surges (80.62\%).

  On a live PyTRIO Qwen3.5-4B run, the gate also intercepted a natural Step-3 explosion ($\mathrm{KL}=25{,}103.55$), restored the Step-2 anchor, halved the learning rate, and recorded KL of 0.03312 at Step~4. This event has no untreated comparator.
  \item \textbf{F2: corrupted shards and edge/HTTP runtimes.} Pre-commit gating blocks every corrupted step with zero false positives, cutting PyTorch MSE by 17.55\% and Metal GPU MLX-LM LoRA loss by 35.04\% (4.00~s vs.\ 6.19~s).

  On a local Tinker-compatible HTTP server, the adapter blocks Steps~5--7, executes three remote rollbacks, and lowers the learning rate (wall-clock 2.44~s vs.\ 9.15~s for Bare). Over ten steps, Bare recovered at the higher initial rate ($2.0552$ vs.\ $2.0752$), so this test validates HTTP rollback correctness rather than loss reduction.
  \item \textbf{F3: backward non-finite values.} After two AdamW warmup steps, we inject NaN inputs (corrupting Bare in 5/5 trials) and $10^{20}$ overflow inputs (infinite gradient norms in 5/5 trials). Pre-commit gating blocks every trial with identical $(\theta, m, v, t)$ hashes.
  \item \textbf{F4: 2-process Gloo consensus.} Sending a corrupted mini-batch to Rank~1 yields 5/5 unanimous vetoes with zero false positives and matching cross-rank $(\theta, m, v, t)$ hashes in 1.91~ms (spike) and 2.33~ms (NaN).
\end{itemize}

\begin{table}[t]
\centering
\caption{Fault-injection safety suite (F1a--F4, 5 trials each, forward KL, backward passes, and AdamW $(\theta, m, v, t)$ SHA-256 checks) alongside live hardware and cloud runs.}
\label{tab:safety}
\renewcommand{\arraystretch}{1.22}
\setlength{\tabcolsep}{6.5pt}
\resizebox{\textwidth}{!}{%
\begin{tabular}{l l c c c c}
\toprule
\textbf{Fault Scenario} & \textbf{Method} & \textbf{TPR} & \textbf{FPR} & \textbf{Key Measured Metric} & \textbf{Verification Scope} \\
\midrule
\multirow{5}{*}{F1a: Moment Hijack (25$\times$)} & Bare / \code{skip\_nonfinite} & $0\%$ & $0\%$ & NLL $1.7492$ / Acc $18.83\%$ & Real fwd KL ($\approx 0.01$), AdamW \\
 & \code{grad\_clip} ($1.0$) & $0\%$ & $0\%$ & NLL $1.1158$ / Acc $72.34\%$ & Real fwd KL, AdamW \\
 & \code{skip\_loss\_ratio} & $100\%$ & $0\%$ & NLL $0.7919$ / Acc $79.61\%$ & Local loss-ratio control \\
 & Post-Update Rollback & $100\%$ & $0\%$ & NLL $1.6544$ / Acc $31.95\%$ & Hijacked $(m_t,v_t)$ (Obs.~\ref{prop:precommit}a) \\
 & WeTrain \code{PreCommitGate} & $100\%$ & $0\%$ & NLL $\mathbf{0.7919}$ / Acc $\mathbf{79.61\%}$ & Matches skip + SHA/audit trail \\
\midrule
\multirow{4}{*}{F1b: 20$\times$ LR KL Surge} & Bare / \code{skip\_nonfinite} / \code{grad\_clip} & $0\%$ & $0\%$ & MaxKL $5.75$ / Acc $48.3\text{--}48.7\%$ & Real fwd KL spike \\
 & \code{skip\_loss\_ratio} & $0\%$ & $0\%$ & MaxKL $5.75$ / Acc $44.92\%$ & Misses pure LR surge \\
 & Post-Update Rollback & $100\%$ & $0\%$ & ObsKL $4.35$ / Acc $80.62\%$ & Direction unflipped (boundary) \\
 & WeTrain \code{PreCommitGate}$^\dagger$ & $100\%$ & $0\%$ & AppKL $\mathbf{0.0235}$ / Acc $79.61\%$ & $185\times$--$245\times$ lower KL \\
\midrule
F1-Live: PyTRIO 4B LN-DPO & WeTrain \code{PreCommitGate} & --- & --- & $25{,}103.55 \to 0.03312$ reported KL & Single event, steps 3 and 4 \\
F2: Corrupted Shard (PyTorch) & Bare $\to$ WeTrain & $100\%$ & $0\%$ & MSE $16.51 \to 13.61$ ($-17.55\%$) & Controlled AdamW (5 trials) \\
F2-Live: MLX-LM \code{SmolLM2} & Bare $\to$ WeTrain & $100\%$ & $0\%$ & Loss $1.0703 \to 0.6953$ ($-35.04\%$) & Live Metal GPU LoRA ($4.00\,\text{s}$) \\
F2-Live: Twinkle/Tinker HTTP & Bare $\to$ WeTrain & $100\%$ & $0\%$ & \code{blk=[5,6,7]}, 3 HTTP rollbacks; Loss $2.055 \to 2.075$ & Local HTTP \code{tinker==0.16.1} ($2.44\,\text{s}$) \\
F3: Real Bwd \code{NaN} / \code{Inf} & WeTrain \code{PreCommitGate} & $100\%$ & $0\%$ & Bare \code{NaN}: 5/5 corrupt; WT 5/5 clean & Full $(\theta,m,v,t)$ SHA exact \\
F4: 2-Proc Gloo Dirty Batch & \code{DistPreCommitBarrier} & $100\%$ & $0\%$ & $1.91\text{--}2.33\,\text{ms}$ sync (5/5 parity) & Cross-rank $(\theta,m,v,t)$ SHA exact \\
\bottomrule
\end{tabular}%
}
\par\vspace{2pt}{\raggedright\scriptsize $^\dagger$F1b uses a prospective \code{\_preview\_adamw\_kl()} dry-run ($2.33\,\text{ms}$ on F1 MLP; Table~\ref{tab:overhead}), which incurs an extra forward pass in production LLM trainers.\par}
\end{table}

\paragraph{Two-GPU TRL experiment.}
We attached an \code{on\_pre\_optimizer\_step} hook to TRL~1.9.0 \code{GRPOTrainer} without modifying the trainer source. We trained \code{Qwen2.5-0.5B-Instruct} on GSM8K for 60 steps (BF16, $\eta=2\times10^{-6}$, $\beta=0$). In fault conditions, rank~1 perturbed local gradients after DDP's backward all-reduce and clipping. Each worker recomputed its local norm. A non-finite norm or a norm above 4 triggered a veto in the gated arms. On veto, the callback cleared gradients by setting them to \code{None}. We measured final DDP weights, without testing equality of the optimizer, scheduler, or global step counters.

\textbf{Detection and agreement.} Table~\ref{tab:trl_nccl} reports 17 attempts, including one failed run. Under FSDP2, the ungated NaN run did not finish. The gated run rejected all three injections and reached 48.40\% accuracy. Under DDP, independent gates detected each fault but disagreed at all three injected steps. Broadcasting one decision reduced the maximum final parameter difference from $4.61\times10^{-5}$ to zero. The ungated run had no decision splits yet diverged by $9.91\times10^{-5}$. A split count alone therefore misses some failures.

\textbf{Clean runs and cost.} On clean FSDP2 runs the gate rejected 0 of 180 steps. Mean reward over the last ten steps rose from 0.543 to 0.562, but greedy accuracy fell by 4.0, 1.6, and 2.2 percentage points for seeds 42--44. The experiment does not isolate the cause. Mean barrier times ranged from 8.20 to 9.31~ms across FSDP2 conditions and reached 14.60~ms in DDP. DDP norm collection took another 30.62~ms. The two timed regions occupied 0.56\% of an 8.01~s step. All arms collected norms, so this fraction does not measure overhead relative to an uninstrumented trainer.

\textbf{Minimal collective baseline.} We compared the gate with an integer MAX reduction of a violation flag on two CPU processes (Gloo loopback, macOS arm64, PyTorch 2.15.0). We crossed $\{0,3.999,4,4.001,+\infty,\mathrm{NaN}\}$ on both ranks with $\tau=4$. After two warm-up grids, 28 grids alternated method order. Both methods agreed in 1,008/1,008 trials (756 vetoes). The gate also identified every rank reporting a non-finite input. Median and 95th-percentile latencies for the slower rank were 105/144~$\mu$s for the flag and 438/556~$\mu$s for the gate. Timings include local decision work and communication, excluding a preceding synchronization. These repeated synthetic inputs test agreement and cost on CPU only.
\textbf{Barrier microbenchmark.} After 50 warm-up iterations, 500 iterations on local Gloo averaged 0.68, 1.00, 1.77, 3.30, and 10.12~ms at 2, 4, 8, 16, and 32 ranks, respectively. At 32 ranks the 95th percentile reached 34.34~ms. Two-GPU NCCL averaged 5.61~ms ($p_{99}=9.42$~ms). These measurements cover a single node.

\begin{table}[t]
\centering
\caption{Multi-GPU TRL \code{GRPOTrainer} over NCCL (2$\times$A800-80GB, \code{Qwen2.5-0.5B-Instruct}, 60 steps, GSM8K test $n=500$ greedy, base 26.4\%). Faults target rank~1 at steps 15, 30, and 45. A step counts as vetoed if any rank rejects it. A split means the ranks disagreed. Parameter differences are measured at the end. The failure lacks an evaluation record.}
\label{tab:trl_nccl}
\renewcommand{\arraystretch}{1.18}
\setlength{\tabcolsep}{4.5pt}
\resizebox{\textwidth}{!}{%
\begin{tabular}{l l l c c c c c r}
\toprule
\textbf{Mode} & \textbf{Arm} & \textbf{Fault} & \textbf{Seeds} & \textbf{GSM8K (\%)} & \textbf{Vetoed (TPR/FPR)} & \textbf{Split Steps} & \textbf{Max $|\Delta w|$} & \textbf{Barrier (ms)} \\
\midrule
FSDP2 & Bare & None & 3 & $49.13\pm0.12$ & --- & 0 & sharded & --- \\
FSDP2 & WeTrain & None & 3 & $46.53\pm1.22$ & $0/180$ ($0\%$) & 0 & sharded & $9.31$ \\
FSDP2 & Bare & Noise & 3 & $47.40\pm0.69$ & --- & 0 & sharded & --- \\
FSDP2 & WeTrain & Noise & 3 & $\mathbf{49.40\pm1.40}$ & $9/9$ ($100\%$/$0\%$) & 0 & sharded & $9.14$ \\
FSDP2 & Bare & \code{NaN} & 1 & Failed & --- & --- & sharded & --- \\
FSDP2 & WeTrain & \code{NaN} & 1 & $\mathbf{48.40}$ & $3/3$ ($100\%$/$0\%$) & 0 & sharded & $8.20$ \\
\midrule
DDP & Bare & Noise & 1 & $44.40$ & --- & 0 & $9.91\times10^{-5}$ & --- \\
DDP & Independent & Noise & 1 & $44.80$ & $3/3$ & \textbf{3/3} & $4.61\times10^{-5}$ & $0.015$ \\
DDP & WeTrain & Noise & 1 & $\mathbf{45.40}$ & $3/3$ ($100\%$/$0\%$) & \textbf{0} & $\mathbf{0.0}$ & $14.60$ \\
\bottomrule
\end{tabular}%
}
\end{table}

\subsection{Control Overhead and Outer-Loop Tools (H3)}
\label{sec:overhead}

Table~\ref{tab:overhead} separates symbolic control latency from signal computation and storage I/O. On synthetic telemetry, the symbolic loop averages 1.1514~ms per step, or 0.0038\% of a 30~s RLVR iteration. Most of this time is spent in telemetry dispatch through the agent bus; bare adapter observation takes 0.0957~ms per step.

Operations excluded from the 1.15~ms figure dominate total overhead. Prospective KL evaluation requires 2.326~ms ($p_{95}=5.277$~ms) even on the compact F1 MLP---roughly $727\times$ slower than the 0.0032~ms mean of \code{PreCommitGate.evaluate} ($831\times$ relative to its median)---and incurs an additional forward pass on large language models. Serializing Ping-Pong rollback anchors takes 2.49~ms for 5~KB, 13.73~ms for a 16~MB LoRA state, and $143.46\pm 85.57$~ms for a 64~MB 35B-LoRA proxy. Per-step checkpointing of full 70~GB bf16 weights is prohibitive, so cloud experiments checkpoint LoRA adapters periodically ($K_{\mathrm{anc}}\ge 2$). Local 2-process Gloo synchronization adds 1.91--2.33~ms; scaling across $W=2\text{--}32$ (Gloo) and 2$\times$A800 NCCL (5.61~ms mean, 8.2--14.6~ms during training) is reported in \S\ref{sec:safety}. On collapse monitoring, short synthetic strings take 0.0148~ms, whereas the monitor averaged 0.2766~ms per 48-token MATH-500 response in the original run and 0.0286~ms in a local MPS repeat. Both exclude generation time. Outer-loop evaluations are summarized below:
\begin{itemize}
  \item \textbf{Collapse monitoring.} On 20 SmolLM2-135M trajectories contrasting diverse sampling with temperature annealing toward greedy decoding, Step-10 AUROC reaches 1.000 for entropy, 0.750 for compression ratio, 0.650 for distinct-4-gram diversity, and 0.850 for composite severity.

  The repeat matched all 16 AUROCs at steps 4, 6, 8, and 10. Warnings preceded the final step by 7.8 steps on average. However, stochastic sampling yields a 38.0\% false-positive rate on healthy steps, indicating that temporal smoothing and persistence confirmation are required before default activation.
  \item \textbf{Zero-GPU static replay.} \code{FlightReplayer} reproduces logged telemetry decisions with 100.0\% parity across 6 candidate \code{max\_kl} policies on a 50-step log in 0.320~ms. Static replay does not simulate weight drift after earlier vetoes.
  \item \textbf{Live lookahead forking.} \code{ShadowForkOrchestrator} runs 3 LR branches concurrently in 23~s on PyTRIO, rejects two unstable branches ($\mathrm{KL}=33.72, 0.2906$), and promotes the safe branch by handle handoff.
  \item \textbf{MCP tool governance (100 controlled episodes).} We evaluated the JSON-RPC~2.0 stdio MCP server as a live subprocess using a synthetic fault-proposal harness (distinct from an autonomous LLM reasoning benchmark). Tool discovery, collapse-spectrum evaluation, causal-prior lookup, and 6-policy flight-log replay complete in 0.093--0.541~ms, while full L1--L4 certification on veRL completes in 22.3~ms. Across 100 governed learning-rate proposals (mean latency 0.512~ms, $p_{95}=0.671$~ms), all 25 valid recoveries in $[2.0, 3.6]\times 10^{-5}$ are approved, all 25 high-magnitude spikes ($>5\times 10^{-4}$) and 25 sub-floor collapses ($<10^{-6}$) are rejected, and all 25 proposals falling within the static box $[10^{-6}, 5\times 10^{-4}]$ yet exceeding the historical memory ceiling ($1.5\times 10^{-4}$) are blocked. Decision accuracy reaches 100/100, compared with 25/100 for an ungoverned pass-through that approves every proposal.
  \item \textbf{Live outer-loop evaluation.} A greedy \code{Qwen2.5-7B-Instruct} controller advised \code{Qwen2.5-0.5B-Instruct} during GSM8K supervised fine-tuning. Every 25 steps from step 25 through 275, it could hold, change the learning rate, or restore the model and AdamW state from the best validation anchor while keeping the current rate. The first 128 GSM8K test examples provided validation feedback. The next 200 measured greedy accuracy. Both subsets overlap with the separate TRL evaluation. Table~\ref{tab:agent_outer} includes 60 original runs and 12 follow-up runs using directional clamping.

  \textbf{Why hard rejection failed.} The MCP server rejected 23 of 33 rate proposals across scenarios (69.7\%, including retries). All 19 high-rate proposals failed. At $\eta=3\times10^{-4}$, the relative limit permits a reduction to no less than $\eta/2.5=1.2\times10^{-4}$, already above the absolute ceiling of $10^{-4}$. No proposal can satisfy both constraints. This is a conflict between policy rules even if the agent diagnoses the problem correctly.

  \textbf{Recovery trade-off.} In the follow-up, the benchmark client adjusted proposals after a server rejection. It allowed a bounded step toward the interval even if the resulting rate remained outside it. This policy temporarily relaxes the absolute bound. In the high-rate condition, the client applied nine changes, seven after clamping, and mean accuracy rose from 2.67\% to 10.83\%. A plateau rule that halved the rate when validation loss stopped improving had the highest mean accuracy in all four scenarios. The rule bypassed MCP, so differences reflect both proposals and enforcement.
\end{itemize}

\begin{table}[t]
\centering
\caption{Separated control-plane latency: symbolic decision hot-path (5,000 steps) vs.\ real-text monitoring, preview KL, and anchor disk IO (overhead audit suite).}
\label{tab:overhead}
\renewcommand{\arraystretch}{1.24}
\setlength{\tabcolsep}{6.5pt}
\resizebox{\textwidth}{!}{%
\begin{tabular}{l r r r r l}
\toprule
\textbf{Control-Plane Component} & \textbf{Mean (ms)} & \textbf{p50 (ms)} & \textbf{p95 (ms)} & \textbf{p99 (ms)} & \textbf{Scope / Property} \\
\midrule
\code{PreCommitGate.evaluate} & $0.0032$ & $0.0028$ & $0.0053$ & $0.0092$ & Pure symbolic veto (synth.) \\
\code{CollapseSpectralMonitor} (synth.) & $0.0148$ & $0.0123$ & $0.0281$ & $0.0396$ & Short synth.\ strings \\
\code{RLVRCurriculumController} & $0.0902$ & $0.0607$ & $0.0909$ & $0.1221$ & Online Beta-Binomial plan \\
\code{FlightRecorder} (disk JSONL) & $0.1165$ & $0.0824$ & $0.2041$ & $0.2953$ & Immutable audit trail \\
\code{ExperimentBridge.observe} & $0.9261$ & $0.9086$ & $1.5121$ & $1.8256$ & Agent bus + policy guard \\
\rowcolor{wtbg}Symbolic Hot-Path Total & $\mathbf{1.1514}$ & $1.0866$ & $1.7857$ & $2.2575$ & 0.0038\% of 30~s (logic only) \\
\midrule
\code{CollapseSpectralMonitor} (real) & $0.2766$ & --- & --- & --- & 48-tok \code{MATH-500} (38\% FPR) \\
\code{\_preview\_adamw\_kl} (F1 MLP) & $2.3260$ & --- & $5.2770$ & --- & Extra fwd+step (LLM: 1 fwd) \\
Ping-Pong Anchor IO ($16\,\text{MB}$) & $13.73$ & --- & --- & --- & \code{torch.save} LoRA proxy \\
Ping-Pong Anchor IO ($64\,\text{MB}$) & $143.46$ & --- & --- & --- & 35B-LoRA proxy ($K_{\mathrm{anc}}\ge 2$) \\
2-Proc Gloo Barrier (spike / NaN) & $1.91\text{--}2.33$ & --- & --- & --- & Local 2-rank; $W=2\text{--}32$ in \S\ref{sec:safety} \\
2$\times$A800 NCCL Barrier ($W=2$)$^*$ & $5.61$ & $6.59$ & $7.78$ & $9.42$ & Live: 8.2--14.6~ms (Table~\ref{tab:trl_nccl}) \\
\code{FlightReplayer} (50-step sweep) & $0.3200$ & --- & --- & --- & 100.0\% static replay parity \\
\bottomrule
\end{tabular}%
}
\par\vspace{2pt}{\raggedright\scriptsize $^*$For 2$\times$A800 NCCL ($W=2$), Mean averages across ranks (Rank~0: 4.66~ms, Rank~1: 6.57~ms), while p50/p95/p99 report the slower rank (Rank~0 p50: 4.70~ms; Rank~1 p50: 6.59~ms).\par}
\end{table}

\begin{table}[t]
\centering
\caption{GSM8K outer-loop study. Each row summarizes three 300-step runs (mean $\pm$ sample SD). Actions are mean counts of holds, rate updates, and rollbacks per run. Rejections count server responses across seeds, including retries. Clamps count client adjustments after rejection. Dashes indicate no MCP check. Bold marks the best mean per scenario.}
\label{tab:agent_outer}
\renewcommand{\arraystretch}{1.06}
\setlength{\tabcolsep}{4.5pt}
\resizebox{\textwidth}{!}{%
\begin{tabular}{l l r r c r r}
\toprule
\textbf{Scenario} & \textbf{Controller} & \textbf{Validation NLL} & \textbf{Accuracy (\%)} & \textbf{Actions (h/lr/rb)} & \textbf{Rej.} & \textbf{Clamp} \\
\midrule
\multirow{6}{*}{High LR ($3\times10^{-4}$)} & None & $1.0471\pm0.0105$ & $3.83\pm0.76$ & 11.0 / 0.0 / 0.0 & --- & --- \\
 & Plateau rule & $\mathbf{0.5980\pm0.0057}$ & $\mathbf{13.83\pm3.21}$ & 6.3 / 4.7 / 0.0 & --- & --- \\
 & Random & $1.2209\pm0.1499$ & $2.17\pm1.61$ & 9.3 / 0.0 / 1.7 & 17 & --- \\
 & LLM, hard & $1.0762\pm0.0223$ & $2.67\pm0.29$ & 10.3 / 0.0 / 0.7 & 19 & --- \\
 & LLM, clamp & $0.6546\pm0.0129$ & $10.83\pm3.21$ & 7.3 / 3.0 / 0.7 & 7 & 7 \\
 & LLM, free & $0.6443\pm0.0743$ & $13.00\pm3.77$ & 8.0 / 2.3 / 0.7 & --- & --- \\
\midrule
\multirow{6}{*}{Low LR ($3\times10^{-8}$)} & None & $0.5809\pm0.0003$ & $35.00\pm1.80$ & 11.0 / 0.0 / 0.0 & --- & --- \\
 & Plateau rule & $0.5809\pm0.0003$ & $\mathbf{36.17\pm2.75}$ & 11.0 / 0.0 / 0.0 & --- & --- \\
 & Random & $0.5742\pm0.0425$ & $34.33\pm1.44$ & 5.0 / 4.3 / 1.7 & 4 & --- \\
 & LLM, hard & $0.5708\pm0.0175$ & $34.17\pm1.26$ & 10.7 / 0.3 / 0.0 & 1 & --- \\
 & LLM, clamp & $0.5725\pm0.0189$ & $35.67\pm1.04$ & 10.0 / 1.0 / 0.0 & 2 & 2 \\
 & LLM, free & $\mathbf{0.5135\pm0.0589}$ & $32.00\pm3.91$ & 9.3 / 1.7 / 0.0 & --- & --- \\
\midrule
\multirow{6}{*}{Corrupt (100--149)} & None & $0.4773\pm0.0005$ & $28.33\pm1.26$ & 11.0 / 0.0 / 0.0 & --- & --- \\
 & Plateau rule & $\mathbf{0.4648\pm0.0012}$ & $\mathbf{31.67\pm2.52}$ & 8.3 / 2.7 / 0.0 & --- & --- \\
 & Random & $0.4982\pm0.0579$ & $26.67\pm11.02$ & 1.7 / 6.3 / 3.0 & 0 & --- \\
 & LLM, hard & $0.5608\pm0.0736$ & $18.50\pm8.23$ & 7.0 / 2.7 / 1.3 & 3 & --- \\
 & LLM, clamp & $0.5083\pm0.0659$ & $26.50\pm11.26$ & 7.0 / 3.3 / 0.7 & 6 & 6 \\
 & LLM, free & $0.4710\pm0.0072$ & $30.83\pm2.36$ & 9.0 / 1.0 / 1.0 & --- & --- \\
\midrule
\multirow{6}{*}{Healthy ($10^{-5}$)} & None & $0.4743\pm0.0012$ & $28.67\pm2.02$ & 11.0 / 0.0 / 0.0 & --- & --- \\
 & Plateau rule & $\mathbf{0.4603\pm0.0021}$ & $\mathbf{33.83\pm2.57}$ & 8.7 / 2.3 / 0.0 & --- & --- \\
 & Random & $0.4979\pm0.0508$ & $24.83\pm7.01$ & 3.7 / 5.7 / 1.7 & 0 & --- \\
 & LLM, hard & $0.4730\pm0.0023$ & $30.67\pm4.37$ & 10.7 / 0.3 / 0.0 & 0 & --- \\
 & LLM, clamp & $0.4731\pm0.0017$ & $31.00\pm5.77$ & 10.7 / 0.3 / 0.0 & 0 & 0 \\
 & LLM, free & $0.4734\pm0.0023$ & $32.00\pm3.61$ & 10.7 / 0.3 / 0.0 & --- & --- \\
\bottomrule
\end{tabular}%
}
\end{table}

\subsection{Cross-Domain RLVR Rollout Efficiency (H4)}
\label{sec:rlvr_eff}

\begin{figure}[t]
\centering
\includegraphics[width=\textwidth]{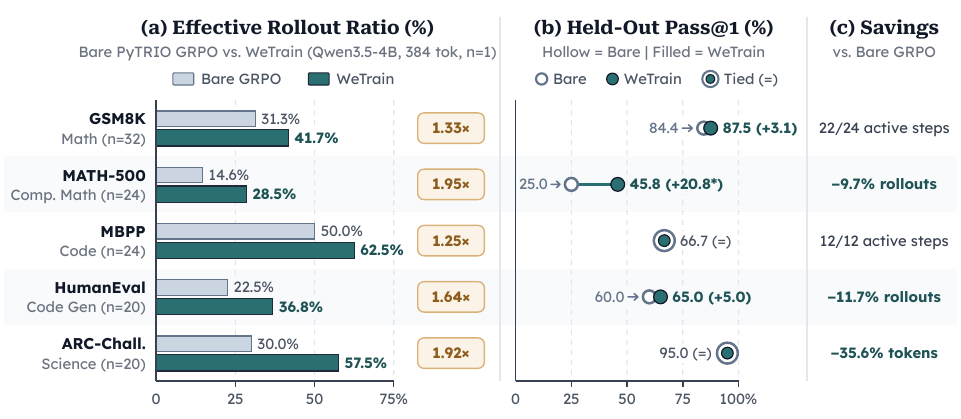}
\caption{Five single-seed comparisons of the full stack with GRPO. An effective rollout belongs to a group containing both correct and incorrect answers. The asterisk marks the MATH-500 comparison with different initial scores (12.5\% and 16.7\%).}
\label{fig:cross_domain}
\end{figure}

Table~\ref{tab:qwen35} and Figure~\ref{fig:cross_domain} compare baseline PyTRIO GRPO against the full WeTrain stack ($n=1$ seed) across five public benchmarks at a 384-token limit. Effective rollout utilization rises by 1.25$\times$--1.95$\times$, while degenerate zero-variance groups fall by 10.0--27.5~pp. Held-out Pass@1 matches or exceeds the baseline using 9.7\%--11.7\% fewer rollouts on MATH-500 and HumanEval, and 35.6\% fewer tokens on ARC-Challenge.

On MATH-500 ($n=24$), the baseline scores 25.0\% ($+12.5$~pp from 12.5\% base) and WeTrain scores 45.8\% ($+29.2$~pp from 16.7\% base); the single-item baseline gap reflects inference variance. Because these single-seed runs test the full stack jointly, multi-seed ablations are needed to isolate individual components.

\begin{table}[t]
\centering
\caption{Cross-domain public RLVR benchmarks on \code{Qwen/Qwen3.5-4B} (LoRA \code{rank=8}, PyTRIO, single seed, \code{max\_tokens=384}). Note that on MATH-500 ($n=24$), the reported net gains correspond to Bare Base $12.5\%$ ($+12.5\text{ pp}$) vs.\ WeTrain Base $16.7\%$ ($+29.2\text{ pp}$). Under dynamic group sizes $G_i$, \emph{Eff.\ Rollout} is rollout-weighted while \emph{Degenerate} is prompt-group-weighted, so the two columns need not sum to $100\%$ (MATH-500, HumanEval).}
\label{tab:qwen35}
\renewcommand{\arraystretch}{1.24}
\setlength{\tabcolsep}{6.5pt}
\resizebox{\textwidth}{!}{%
\begin{tabular}{l l c c c c c}
\toprule
\textbf{Benchmark} & \textbf{Scale (Train + Eval)} & \textbf{Eff.\ Rollout (Bare $\to$ WT)} & \textbf{Degenerate (Bare $\to$ WT)} & \textbf{Non-Empty Steps} & \textbf{Held-Out Pass@1} & \textbf{Additional observation} \\
\midrule
GSM8K & $48 \times 24$ + $32$ test & $31.25\% \to 41.67\%$ ($1.33\times$) & $68.75\% \to 58.33\%$ & $18/24 \to 22/24$ & $84.4\% \to 87.5\%$ & Step 12: +12.5 pp \\
MATH-500 & $24 \times 12$ + $24$ test & $14.58\% \to 28.46\%$ ($1.95\times$) & $85.42\% \to 72.92\%$ & $5/12 \to 9/12$ & $25.0\% \to 45.8\%$ & $-9.7\%$ rollouts \\
MBPP & $24 \times 12$ + $24$ test & $50.00\% \to 62.50\%$ ($1.25\times$) & $50.00\% \to 37.50\%$ & $11/12 \to 12/12$ & $66.7\% \to 66.7\%$ & 0 empty steps \\
HumanEval & $20 \times 10$ + $20$ test & $22.50\% \to 36.79\%$ ($1.64\times$) & $77.50\% \to 67.50\%$ & $7/10 \to 9/10$ & $60.0\% \to 65.0\%$ & $-11.7\%$ rollouts \\
ARC-Challenge & $20 \times 10$ + $20$ test & $30.00\% \to 57.50\%$ ($1.92\times$) & $70.00\% \to 42.50\%$ & $7/10 \to 10/10$ & $95.0\% \to 95.0\%$ & $-35.6\%$ tokens \\
\bottomrule
\end{tabular}%
}
\end{table}

\subsection{Long-CoT RLVR: 4B Results and 35B/27B Controls (H5)}
\label{sec:rlvr_main}

\begin{figure}[t!]
\centering
\includegraphics[width=\textwidth]{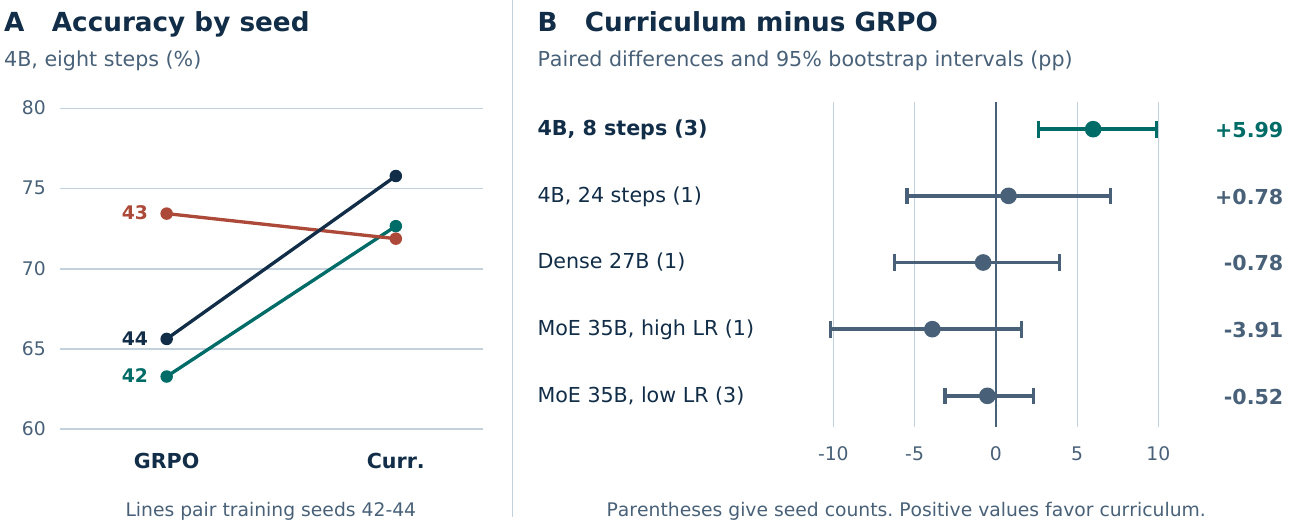}
\caption{Routing effects vary across seeds and protocols. (A) The 4B curriculum arm improves over GRPO in two of three paired seeds. (B) Intervals resample evaluation items conditional on the fitted models. High and low 35B rates are $4\times10^{-5}$ and $10^{-5}$. The 24-step run also changed the screening pool.}
\label{fig:longcot}
\end{figure}

We order the long-CoT RLVR results by statistical strength: first the 3-seed same-session \code{Qwen/Qwen3.5-4B} study on a held-out split (Part~A, Table~\ref{tab:longcot}), then the held-out \code{Qwen/Qwen4-35B-A3B} and dense \code{Qwen/Qwen3.8-27B} runs (Part~B), and finally earlier exploratory \code{offset=200} probes (Part~C). All runs keep \code{CriticCalibrationGate} at $\alpha=0$.

\paragraph{Main 3-Seed Held-out Qwen3.5-4B Study (Part~A).}
We conducted a same-session comparison across four arms and three seeds on a held-out 64-problem MATH-500 split, using \code{avg@2} evaluation, 384 evaluation samples per arm across seeds, and a 1,024-token response cap over eight training steps. Screening retained 12 mixed-outcome prompts out of 64, corresponding to 81.25\% static zero-variance waste. Table~\ref{tab:longcot}A and Figure~\ref{fig:longcot}A--B summarize the results:
\begin{itemize}
  \item \textbf{Paired accuracy.} WeTrain (Curr.) scored 72.66\%, 71.88\%, and 75.78\% on seeds 42--44. Against GRPO the paired changes were $+9.38$, $-1.56$, and $+10.16$~pp. A two-sided sign flip over these three seed differences alone gives $p=0.50$. The item-level estimates below describe these trained models.
  \begin{itemize}[itemsep=1.2pt, topsep=2pt]
    \item vs.\ Base: $+7.03$~pp (95\% CI $[3.65,10.94]$, $p<0.0001$, 16 wins, 0 losses).
    \item vs.\ GRPO: $+5.99$~pp (CI $[2.60,9.90]$, $p=0.00081$, Holm $0.00243$, 16 wins, 2 losses).
    \item vs.\ DAPO: $+4.43$~pp (CI $[1.82,7.55]$, $p=0.00453$, Holm $0.00906$, 15 wins, 3 losses).
    \item vs.\ Curr.+Surp.: $+3.39$~pp (CI $[1.04,5.99]$, $p=0.01709$, Holm $0.01709$, 12 wins, 3 losses).
  \end{itemize}
  \item \textbf{Efficiency.} Curriculum alone used 38.0 fewer tokens per response than GRPO, with 7.55~pp less truncation. It took 714.4~s versus 707.9~s for GRPO and 809.4~s for DAPO. Adding surprisal weighting shortened runtime but reduced accuracy.
  \item \textbf{Stage~1 critic gate.} Across all three 4B seeds, the calibration gate kept $\alpha=0.0$. On seed~43, the Brier score passed ($0.2046<0.22$), but low class separation ($\Delta V=-0.0062$) prevented activation. Two seeds showed monotone validation-loss decreases from $k=0$ to $k=3$, and two localized a dropped minus sign zero-shot.
\end{itemize}

\paragraph{Per-Step Audit, Ablations, and 24-Step Horizon (Table~\ref{tab:ablation4b}).}
In the reported training summaries, WeTrain (Curr.) had a lower effective rollout fraction than GRPO (81.25\% vs.\ 86.46\%) despite higher evaluation accuracy. All four arms used $4.0\times10^{-5}$ and reported zero vetoes.

The archived long-CoT runner logs a cumulative effective fraction, not a per-step fraction. It counts both all-correct and all-incorrect groups as ineffective. A lower value alone cannot distinguish mastery from failure.

Table~\ref{tab:ablation4b} compares fixed $G_i$, Dr.~GRPO, and a 24-step run over the $n=192$ pool (35 intermediate-difficulty prompts, reusing cached screening and Stage~1 anchors):
\begin{itemize}
  \item \textbf{Adaptive vs.\ fixed $G_i$.} Fixing $G_i=6$ over three seeds yields $69.53\pm 3.41\%$, a $+5.73$~pp gain over its own 63.80\% baseline ($p=0.0057$). Because this follow-up session started 2.60~pp lower than Table~\ref{tab:longcot}A ($p=0.0510$), the raw final gap of $+3.91$~pp (73.44\% vs.\ 69.53\%) overstates the effect.

  Under Difference-in-Differences, the adaptive-minus-fixed contrast is $+1.30$~pp ($p=0.589$, n.s.; 13W/11L). We therefore do not claim a standalone accuracy gain for adaptive group sizing without a same-session rerun.
  \item \textbf{Dr.~GRPO comparison.} Omitting group-level scaling scores $72.40\pm 6.07\%$, up $+8.59$~pp over its own baseline ($p<0.0001$). Under DiD, WeTrain (Curr.) trails Dr.~GRPO by 1.56~pp ($p=0.477$, n.s.), with comparable response length and truncation (Table~\ref{tab:ablation4b}).

  The two sessions have different baseline scores. Subtracting the baseline shift is descriptive and cannot rule out method-specific changes between sessions.
  \item \textbf{24-step horizon.} With three times as many steps on a 35-prompt pool, GRPO leads at Step~8, trails slightly at Step~16, and finishes within one percentage point at Step~24 (75.00\% vs.\ 75.78\%, $p=1.000$). Relative to the 8-step study, response length reverses and the runtime gap widens (from $+0.9\%$ to $+18.7\%$), with WeTrain (Curr.) producing 107.9 more tokens.

During steps 17--24, reported training pass rates and response lengths were 0.849 and 535 tokens for cyclic GRPO versus 0.786 and 742 tokens for curriculum. Different prompt selection can change both measures.
\end{itemize}

\begin{table}[t]
\centering
\caption{Long-CoT \code{MATH-500} evaluations ordered by statistical strength. Part~A: same-session 3-seed \code{Qwen/Qwen3.5-4B} on held-out \code{offset=320..383} (64 probs $\times$ \code{avg@2} $\times$ 3 seeds = 384 eval. samples/arm, \code{max\_tokens=1024}). Part~B: \code{Qwen/Qwen4-35B-A3B} on held-out \code{offset=320..383} (\code{max\_tokens=1536}; \code{4e-5} $n=1$ \code{seed=42}, \code{1e-5} 3 seeds \code{42--44} = 384 eval. samples/arm; all final diffs n.s.). Part~C: exploratory \code{offset=200} probes ($n=1$): 64-prob \code{avg@2} (GRPO vs.\ Base $p=0.0397^*$; WeTrain vs.\ GRPO $p=0.126$, n.s.) and 24-prob four-arm probe (B1/M1 Session~1, B2/A2 Session~2). Archive log keys are listed in Appendix~\ref{app:swanlab}.}
\label{tab:longcot}
\renewcommand{\arraystretch}{1.22}
\setlength{\tabcolsep}{6pt}
\resizebox{\textwidth}{!}{%
\begin{tabular}{l c c c c c c}
\toprule
\textbf{Arm / Study} & \textbf{Held-Out (Base $\to$ Final)} & \textbf{Net Gain} & \textbf{Eff.\ Rollout} & \textbf{Train Toks / Trunc} & \textbf{Eval Toks / Trunc} & \textbf{Wall-Clock} \\
\midrule
\multicolumn{7}{l}{\textit{Part A (Main): \code{Qwen3.5-4B}, Held-out 64-Prob \code{avg@2} $\times$ 3 Seeds (\code{offset=320..383}, 8 steps, Same-Session)}} \\
GRPO (seeds 42/43/44) & $66.41\pm 2.07\% \to 67.45\pm 5.32\%$ & $+1.04\text{ pp}$ & $86.46\%$ & $916.4$ / $47.92\%$ & $661.8$ / $26.30\%$ & $707.9\,\text{s}$ \\
DAPO (42/43/44) & $66.41\pm 2.07\% \to 69.01\pm 3.16\%$ & $+2.60\text{ pp}$ ($+1.56$ vs.\ GRPO, n.s.) & $91.14\%$ & $924.0$ / $47.94\%$ & $653.5$ / $23.70\%$ & $809.4\,\text{s}$ \\
WeTrain (Curr.+Surp., $\gamma_s=0.25$) & $66.41\pm 2.07\% \to 70.05\pm 2.51\%$ & $+3.65\text{ pp}$ ($p=0.0524$) & $78.13\%$ & $900.0$ / $39.07\%$ & $654.9$ / $23.18\%$ & $661.0\,\text{s}$ \\
\rowcolor{wtbg}WeTrain (Curr., $\gamma_s=0$) & $66.41\pm 2.07\% \to \mathbf{73.44\pm 2.07\%}$ & $+7.03\text{ pp}$ ($p<0.0001^{***}$) & $81.25\%$ & $901.4$ / $38.54\%$ & $623.7$ / $18.75\%$ & $714.4\,\text{s}$ \\
\midrule
\multicolumn{7}{l}{\textit{Part B (Scale Boundary): \code{Qwen4-35B-A3B}, Held-out 64-Prob \code{avg@2} (\code{offset=320..383}, 8 steps; \code{4e-5}: $n=1$, \code{1e-5}: 3 seeds 42--44)}} \\
GRPO (\code{lr=4e-5}, pool 10/64) & $87.50\% \to 85.94\%$ & $-1.56\text{ pp}$ ($p=0.80$, n.s.) & $68.75\%$ & $818.6$ / $22.40\%$ & $516.8$ / $3.91\%$ & $1425.9\,\text{s}$ \\
DAPO (\code{lr=4e-5}, 10/64) & $87.50\% \to 85.16\%$ & $-2.34\text{ pp}$ ($p=0.59$, n.s.) & $65.00\%$ & $728.8$ / $15.83\%$ & $514.8$ / $4.69\%$ & $3882.0\,\text{s}^\dagger$ \\
WeTrain (Curr.+Surp., \code{4e-5}) & $87.50\% \to 82.81\%$ & $-4.69\text{ pp}$ ($p=0.15$, n.s.) & $75.00\%$ & $877.3$ / $19.27\%$ & $526.6$ / $5.47\%$ & $3902.9\,\text{s}^\dagger$ \\
WeTrain (Curr., \code{4e-5}, 10/64) & $87.50\% \to 82.03\%$ & $-5.47\text{ pp}$ ($p=0.15$, n.s.) & $81.25\%$ & $896.3$ / $23.44\%$ & $533.8$ / $5.47\%$ & $1293.5\,\text{s}$ \\
GRPO (\code{lr=1e-5}, 3s, 18/128) & $84.11\pm 1.80\% \to 84.64\pm 3.93\%$ & $+0.52\text{ pp}$ ($p=0.8563$, n.s.) & $77.09\%$ & $725.0$ / $13.37\%$ & $529.5$ / $4.43\%$ & --- \\
\rowcolor{wtbg}WeTrain (Curr., \code{1e-5}, 3s)$^\ddagger$ & $84.11\pm 1.80\% \to 84.11\pm 0.45\%$ & $+0.00\text{ pp}$ ($-0.52$ vs.\ GRPO, n.s.) & $86.46\%$ & $760.7$ / $14.22\%$ & $514.9$ / $4.43\%$ & --- \\
\multicolumn{7}{l}{\textit{Cross-Architecture Dense Comparison: \code{Qwen3.8-27B} (\code{lr=1e-5}, pool 16/128, \code{seed=42}, KL $\approx 0.00011$, $37\times$ below MoE)}} \\
GRPO (Dense 27B, 1s) & $75.00\% \to 78.12\%$ & $+3.12\text{ pp}$ ($p=0.3984$, n.s.) & $71.88\%$ & $1228.7$ / $38.02\%$ & $829.2$ / $15.62\%$ & $1077.5\,\text{s}$ \\
WeTrain (Curr., Dense 27B, 1s) & $75.00\% \to 77.34\%$ & $+2.34\text{ pp}$ ($-0.78$ vs.\ GRPO, $p=1.00$) & $81.25\%$ & $1219.6$ / $35.94\%$ & $849.8$ / $15.62\%$ & $1081.5\,\text{s}$ \\
\midrule
\multicolumn{7}{l}{\textit{Part C (Exploratory): \code{Qwen4-35B-A3B}, \code{offset=200} Prior Probes ($n=1$; 64-Prob 10 steps \& 24-Prob 12 steps)}} \\
GRPO (64p \code{avg@2}, 128r) & $79.69\% \to 73.44\%$ & $-6.25\text{ pp}$ ($p=0.0397^*$) & $50.00\%$ & $494.3$ / $4.44\%$ & $517.8$ / $5.47\%$ & $971.0\,\text{s}$ \\
WeTrain (Curr.+Surp., 64p) & $79.69\% \to 77.34\%$ & $-2.34\text{ pp}$ ($+3.91$ vs.\ GRPO, n.s.) & $80.00\%$ & $727.4$ / $18.89\%$ & $532.0$ / $5.47\%$ & $1277.4\,\text{s}$ \\
B1. GRPO (24p, S1) & $87.50\% \to 83.33\%$ & $-4.17\text{ pp}$ & $58.33\%$ & $650.9$ / $9.72\%$ & $556.1$ / $12.50\%$ & $1187.2\,\text{s}$ \\
B2. DAPO (24p, S2) & $91.67\% \to 83.33\%$ & $-8.33\text{ pp}$ & $66.67\%$ & $779.2$ / $17.36\%$ & $555.5$ / $12.50\%$ & $2598.6\,\text{s}$ ($2.21\times$ vs.\ M1) \\
A2. WeTrain (Curr., 24p, S2) & $91.67\% \to 79.17\%$ & $-12.50\text{ pp}$ & $83.33\%$ & $645.2$ / $9.72\%$ & $527.5$ / $4.17\%$ & $1423.7\,\text{s}$ \\
M1. WeTrain (Curr.+Surp., 24p, S1) & $87.50\% \to 91.67\%$ & $+4.17\text{ pp}$ & $63.89\%$ & $608.2$ / $6.94\%$ & $483.5$ / $4.17\%$ & $1174.2\,\text{s}$ \\
\bottomrule
\end{tabular}%
}
\vspace{1pt}
{\scriptsize $^\dagger$The service slowed during these runs, confounding time comparisons. $^\ddagger$Seed~43 resumed after a 409 conflict using the cached pool and Stage~1 anchor. We omit pooled runtime here. At step eight, GRPO scored 88.28/85.16/80.47\% and curriculum scored 84.38/83.59/84.38\% on seeds 42--44.}
\end{table}

\begin{table}[t]
\centering
\caption{Follow-up \code{Qwen/Qwen3.5-4B} component ablations (3 seeds \code{42--44}, Table~\ref{tab:longcot}A protocol, \code{offset=320..383}, \code{avg@2}, reusing exact cached hard pool and Stage~1 anchors; cross-session ablation Base $63.80\pm 1.80\%$ vs.\ Table~\ref{tab:longcot}A Base $66.41\pm 2.07\%$) and 24-step long-horizon check ($n=192$ pool, 35 intermediate-difficulty prompts, \code{seed=42}, 0 vetoes across all arms).}
\label{tab:ablation4b}
\renewcommand{\arraystretch}{1.12}
\setlength{\tabcolsep}{5pt}
\resizebox{\textwidth}{!}{%
\begin{tabular}{l c c c c c c}
\toprule
\textbf{Arm / Protocol} & \textbf{Base $\to$ Final} & \textbf{Gain vs.\ Own Base} & \textbf{Curr.\ $-$ Arm (DiD / Raw)} & \textbf{Eff.\ Roll.} & \textbf{Eval Toks / Trunc} & \textbf{Wall-Clock} \\
\midrule
\multicolumn{7}{l}{\textit{3-Seed Component Ablation (8 steps, \code{pool=12/64}, seeds \code{42/43/44}; Session B Base $-2.60$~pp vs.\ A, $p=.051$)}} \\
GRPO (Sess.~A, Table~\ref{tab:longcot}A) & $66.41\pm 2.07\% \to 67.45\pm 5.32\%$ & $+1.04\text{ pp}$ & $+5.99$ ($p=.00081^{***}$, same) & $86.46\%$ & $661.8$ / $26.30\%$ & $707.9\,\text{s}$ \\
\code{curr\_fixed\_g} (Sess.~B, $G_i=6$) & $63.80\pm 1.80\% \to 69.53\pm 3.41\%$ & $+5.73\text{ pp}$ ($p=.0057$) & $+1.30$ DiD ($p=.589$) / $+3.91$ raw & $80.21\%$ & $641.2$ / $23.70\%$ & $646.1\,\text{s}$ \\
\code{dr\_grpo} (Sess.~B, \code{std=1}) & $63.80\pm 1.80\% \to 72.40\pm 6.07\%$ & $+8.59\text{ pp}$ ($p<.0001$) & $-1.56$ DiD ($p=.477$) / $+1.04$ raw & $84.37\%$ & $617.6$ / $19.01\%$ & $810.5\,\text{s}$ \\
\rowcolor{wtbg}WeTrain (Curr., Sess.~A, ref.) & $66.41\pm 2.07\% \to \mathbf{73.44\pm 2.07\%}$ & $+7.03\text{ pp}$ ($p<.0001$) & --- & $81.25\%$ & $623.7$ / $18.75\%$ & $714.4\,\text{s}$ \\
\midrule
\multicolumn{7}{l}{\textit{24-Step Longer-Horizon Check (\code{pool=35/192}, \code{seed=42}; Steps 8 / 16 / 24 Pass@1)}} \\
GRPO (24s, \code{23/24} active) & $64.06\% \to 75.00\%$ (71.9/75.8/75.0) & $+10.94\text{ pp}$ ($p=.0183^*$) & $+0.78$ ($p=1.00$, same) & $66.67\%$ & $455.9$ / $11.72\%$ & $1235.5\,\text{s}$ \\
\rowcolor{wtbg}WeTrain (Curr., 24s, 24/24) & $64.06\% \to 75.78\%$ (69.5/76.6/75.8) & $+11.72\text{ pp}$ ($p=.0066^{**}$) & --- & $68.75\%$ & $563.8$ / $14.06\%$ & $1466.3\,\text{s}$ \\
\bottomrule
\end{tabular}%
}
\end{table}

\paragraph{Cross-model comparisons (Part~B).}
To see how curriculum routing behaves on a near-ceiling sparse MoE model, we ran held-out 64-problem evaluations (\code{offset=320..383}, \code{eval\_k=2}, \code{max\_tokens=1536}, 8 steps; Table~\ref{tab:longcot} Part~B and Figure~\ref{fig:longcot}B):
\begin{itemize}
  \item \textbf{35B MoE at \code{4e-5} (single seed).} From an 87.50\% baseline with 84.38\% static waste, all four arms fell slightly below Base, and none of the paired differences were significant (Table~\ref{tab:longcot}B). WeTrain (Curr.) recorded the highest effective rollout (81.25\%) and shortest runtime, while trailing GRPO by 3.91~pp ($p=0.3125$).
  \item \textbf{35B MoE at \code{1e-5} (3 seeds).} Lowering the learning rate fourfold, doubling the screening pool to 128 prompts (18 retained), and running three seeds (384 evaluation rollouts/arm) changed the outcome. Across all three seeds, WeTrain (Curr.) led at Step~4 ($+2.08$~pp), raised effective rollout (86.46\% vs.\ 77.09\%), and shortened responses by 14.6 tokens.

  At step eight the means were $84.11\pm0.45\%$ and $84.64\pm3.93\%$ ($p=0.8563$). Per-step KL was near 0.0041 for both arms.
  \item \textbf{Dense Qwen3.8-27B comparison (single seed).} Per-step KL was approximately 0.00011, compared with 0.0041 on the 35B MoE. Model family, size, and routing changed together, so this comparison cannot isolate a routing effect.

  WeTrain (Curr.) matched GRPO in runtime, raised effective rollout by $+9.37$~pp, and ended at 77.34\% versus 78.12\% ($-0.78$~pp, $p=1.000$).
  \item \textbf{Expanded Stage~1 critic (192 prompts).} Over 24 pretraining steps, validation BCE and Brier decreased monotonically from $k=0$ to $k=2$--$3$. Yet the value-head-free LoRA critic collapsed near the global base-rate prior (separation 0.0120, well below 0.12), so the calibration gate remained at $\alpha=0.0$ across every evaluation.
\end{itemize}
Taken together, Parts~A and~B distinguish three operating regimes. Dense \code{4B} (66\% base, frequent truncation) exhibits a statistically significant accuracy gain from curriculum routing, whereas dense \code{27B} and sparse \code{35B} MoE primarily show higher active rollout utilization, and \code{35B} additionally exhibits lower between-seed standard deviation and an earlier performance peak.

\paragraph{Exploratory Probes (Part~C).}
Single-seed runs on \code{offset=200} motivated the 1,536-token protocol. Raising the token budget from 384 to 1,536 lifted base Qwen4-35B-A3B Pass@1 from 50.00\% to 87.50\%, leaving 10 mixed-outcome prompts among 48 screened.

On the 64-problem probe, GRPO declined relative to Base ($p=0.0397^*$), whereas WeTrain (Curr.+Surp.) retained 77.34\% with 80.0\% effective rollout (versus 50.0\% for GRPO). Its critic localized a dropped minus sign zero-shot while staying at $\alpha=0$. On the 24-problem cross-session probe, WeTrain (Curr.+Surp.) scored 91.67\% (Table~\ref{tab:longcot}C).

We treat these probes strictly as exploratory and base our primary conclusions on Part~A. Two earlier 384-token studies, indexed in Appendix~\ref{app:swanlab}, similarly documented short-window truncation noise: ungated TD(0) and GAE critics changed Pass@1 by $-4.17$ and $-16.67$~pp, compared with GRPO ($+12.50$~pp) and WeTrain (Curr.+Surp.) ($+8.33$~pp). The accompanying Qwen4-35B-A3B cross-benchmark runs maintained out-of-distribution accuracy on GSM8K, ARC, and HumanEval, while trailing GRPO in-domain on MATH-500 and MBPP.

\paragraph{Cross-scale \code{veRL 0.8.0} verification (0.5B $\to$ 1.5B $\to$ 7B; 55 GPU runs).}
To test whether our control-plane findings transfer to a second open-source RLVR engine, we ran 55 controlled BF16 GPU runs on $2\times$A800-80GB using unmodified \code{verl 0.8.0} primitives (\code{compute\_grpo\_outcome\_advantage}, \code{compute\_policy\_loss\_vanilla}, and \code{kl\_penalty} with \code{low\_var\_kl}) paired with in-process HuggingFace \code{model.generate} rollouts (since no \code{vllm} wheel was available for Python~3.12/\code{cu130}; not full Ray+vLLM \code{RayPPOTrainer}). All arms shared a 36-rollout/step compute budget and identical greedy GSM8K held-out evaluation ($n=200$). WeTrain attached through \code{VeRLControlAdapter}, \code{PreCommitGate}, \code{RLVRCurriculumController}, and a scale-calibrated \code{AdaptiveKLLRController} (early-step relative KL baseline, CoT length guard, and safe-anchor rollback with momentum reset). Table~\ref{tab:verl_scale} summarizes the cross-scale outcomes.

\begin{table}[htbp]
\centering
\caption{Real \code{veRL 0.8.0} (\code{core\_algos} + HF rollout) cross-scale verification on GSM8K ($n=200$ greedy, 36 rollouts/step, 55 total GPU runs).}
\label{tab:verl_scale}
\renewcommand{\arraystretch}{1.20}
\setlength{\tabcolsep}{4.5pt}
\resizebox{\textwidth}{!}{%
\begin{tabular}{@{}l c l c c c l@{}}
\toprule
\textbf{Model / Regime} & \textbf{Base} & \textbf{Arm (Seeds)} & \textbf{Final Acc (\%)} & \textbf{Eff.\ Roll.\ (\%)} & \textbf{Mean KL} & \textbf{Governance Outcome} \\
\midrule
0.5B, p48, 16st & 23.0\% & \code{bare} (3s) & $44.00\pm2.29$ & $64.2$ & 0.0525 & 0/48 vetoes \\
0.5B, p48, 16st & 23.0\% & \code{wetrain\_fixed\_g} (3s) & $42.50\pm3.12$ & \textbf{75.0} & 0.0649 & 3/48 \code{pg\_loss} FP$^\dagger$ \\
0.5B, p48, 16st & 23.0\% & \code{wetrain\_curr} (3s) & $41.00\pm7.09$ & \textbf{74.5} & 0.0690 & 1/48 \code{pg\_loss} FP$^\dagger$ \\
0.5B, p48, NaN st6 & 23.0\% & \code{bare} / \code{wetrain\_curr} (1s) & crash / \textbf{38.00} & -- / 74.1 & -- & \code{bare} CUDA assert; 1/12 veto \\
\midrule
0.5B, p192, KL$\le$0.10 & 23.0\% & \code{bare} / \code{fixed\_g} / \code{curr} (3s) & 42.3 / 41.3 / 35.7 & 62.3 / 61.6 / 61.9 & .067 / .065 / .107 & \textbf{39/72 deadlock} on \code{curr} \\
0.5B, p48, 20st & 23.0\% & \code{bare} (3s) & $40.83\pm2.75$ & $65.3$ & 0.0731 & 0/60 vetoes \\
0.5B, p48, 20st & 23.0\% & \code{curr\_hard\_veto} (3s) & $35.50\pm5.00$ & $78.0$ & 0.0844 & \textbf{25/60 deadlock} \\
0.5B, p48, 20st & 23.0\% & \code{curr\_adaptive\_kl} (3s) & \textbf{42.83$\pm$2.08} & $76.7$ & 0.0578 & \textbf{0/60 vetoes}, 35 damp \\
0.5B, p48, 20st & 23.0\% & \code{curr\_anchor\_rollback} (3s) & \textbf{42.50$\pm$3.97} & $77.0$ & \textbf{0.0463} & \textbf{0/60 vetoes}, 2 rb ($t{=}{+}6.73^*$) \\
\midrule
1.5B, p48, 256tok & 63.5\% & \code{bare} / \code{curr\_rel\_*} (2s) & 62.0 / 56.8--59.5 & 68.8 / \textbf{80.2--82.6} & 0.008--0.009 & 0 triggers; CoT collapse \\
1.5B, p256, 512tok & 68.5\% & \code{bare} / \code{rel\_tr} (2s) & 71.75 / 70.00 & 67.1 / \textbf{71.4} & .0012 / \textbf{.0008} & 0 FP; collapse resolved \\
\midrule
7B LoRA, p64, 512tok & 91.5\% & \code{bare} / \code{rel\_tr} (2s) & 91.00 / \textbf{91.75} & 13.5 / \textbf{20.5} & .0029 / \textbf{.0009} & 0 FP; +52\% rel.\ eff.\ roll. \\
7B LoRA, NaN st4 & 91.5\% & \code{bare} / \code{rel\_tr} (1s) & crash / \textbf{90.50} & -- / 9.7 & -- & \code{bare} CUDA assert; 1/8 veto \\
7B LoRA, lr=2e-4 & 91.5\% & \code{bare} / \code{curr\_*} (1s) & 89.50 / \textbf{91.00} & 11.1 / 12.0 & .0047 / \textbf{.0005} & 0 triggers (routing effect) \\
\bottomrule
\end{tabular}%
}
\vspace{2pt}
{\footnotesize $^\dagger$On-policy GRPO \code{pg\_loss} oscillates near zero; setting \code{max\_loss\_ratio=None} removed all false positives. $^*$Paired contrast \code{curr\_anchor\_rollback} $-$ \code{curr\_hard\_veto} $=+7.00\pm1.80$~pp ($t=+6.73$, $\mathrm{df}=2$). On 1.5B and 7B, static/relative KL gates fired zero times in the healthy low-KL regime.}
\end{table}

Four results stand out. First, transient gradient NaN protection transfers across a $14\times$ parameter span: unguarded \code{bare} crashed with \code{CUDA error: device-side assert triggered} on both \code{0.5B} and \code{7B}, whereas \code{PreCommitGate(reject\_non\_finite=True)} issued one exact veto with zero false positives and completed cleanly (38.00\% on \code{0.5B}, 90.50\% on \code{7B}). Second, skip-only cumulative-KL caps reproduce the expected hard-veto deadlock live (\code{39/72} vetoes on the 192-problem pool; \code{25/60} on the 48-problem pool, dropping accuracy to 35.50\%), whereas adaptive KL/LR damping (42.83\%, 0/60 vetoes) and anchor rollback with momentum clear (42.50\%, 0/60 vetoes, KL reduced by 36.7\%, $+7.00\pm1.80$~pp over hard veto, $t=+6.73$) eliminate it. Third, curriculum routing consistently raises effective rollout ratio across all three scales ($+10.3$--$12.7$~pp at \code{0.5B}, $+4.3$--$13.8$~pp at \code{1.5B}, and $+52\%$ relative from 13.5\% to 20.5\% on near-ceiling \code{7B}), with gains driven by prompt routing rather than dynamic $G_i$. Fourth, mean KL contracts by two orders of magnitude from \code{0.5B} (0.05--0.18) to \code{1.5B} (0.001--0.010) and \code{7B} (0.0004--0.004), confirming that absolute KL caps are not scale-invariant and that \code{max\_loss\_ratio} should be disabled for zero-centered GRPO \code{pg\_loss}.

\subsection{Summary of RLVR Findings}
\begin{tcolorbox}[
  breakable,
  colback=wtbg, colframe=wtnavy!35, colbacktitle=wtnavy, coltitle=white,
  fonttitle=\small\bfseries, arc=3pt, boxrule=0.6pt,
  toptitle=6pt, bottomtitle=5pt, left=14pt, right=14pt, top=11pt, bottom=11pt,
  before skip=10pt, after skip=14pt,
  title={Synthesis of RLVR Findings}
]
\small
In the eight-step 4B comparison, curriculum routing without surprisal weighting scored 73.44\% against 67.45\% for GRPO. All arms kept the learning rate fixed and recorded zero vetoes. This experiment measures a policy difference under a common control plane. It cannot establish an accuracy gain from the gate or the bridge.

The comparison with fixed group sizes used different sessions. Subtracting the baseline shift gives a 1.30 percentage point contrast ($p=0.589$), but cannot remove unmeasured session effects. The Dr.~GRPO contrast was also inconclusive. At 24 steps, a single run on a larger pool yielded a gap of 0.78 percentage points. Both horizon and pool changed.

For the 35B MoE, the final curriculum-minus-GRPO contrast was $-0.52$ percentage points (95\% paired interval $[-3.125,2.344]$). The sample standard deviations were 0.45 and 3.93 percentage points across three seeds. This small sample does not establish a stability advantage or equivalence.

Separately, 55 real \code{verl 0.8.0} (\code{core\_algos} + HF rollout) GPU runs from \code{0.5B} to \code{7B} confirmed NaN crash prevention at both endpoints, reproduced cumulative-KL skip-only veto deadlock and resolved it via adaptive damping/anchor rollback, and showed that absolute KL thresholds do not transfer across scales without baseline calibration.
\end{tcolorbox}

\section{Related Work}
\label{sec:related}

\paragraph{Training Engines and Fault Handling.}
Data-parallel training synchronizes gradients~\citep{li2020ddp}. A fault after that synchronization can still affect a local optimizer. Our synthetic perturbations isolate this window, distinct from instruction-level fault injection~\citep{altenbernd2026sdc}. Existing mechanisms include optimizer-level skipping based on loss or gradient norm~\citep{olmoskip}, instability monitoring~\citep{huang2026monitor}, fine-grained checkpointing~\citep{mohan2021checkfreq}, and large-run recovery procedures. PaLM restarted from an earlier checkpoint and bypassed batches after spikes~\citep{chowdhery2023palm}. Llama~3 used checkpoints for recovery and debugging~\citep{dubey2024llama3}. We ask which host actions are available after detection. For one threshold, a reduced flag is faster and sufficient for agreement. Gathering measurements also exposes rank-level evidence for diagnosis.

\paragraph{Adaptive control.}
Population-based training changes hyperparameters across concurrent trials~\citep{jaderberg2017pbt}. Language-model agents can suggest hyperparameters~\citep{liu2024hpo}, and SOLAR learns online rate corrections~\citep{shang2026solar}. AI Training Manager already couples telemetry to bounded, verified interventions during training~\citep{rao2026manager}. Our emphasis is the contract between a controller and heterogeneous hosts, including how a client responds when every proposed learning rate would violate a policy. We do not benchmark these systems head to head.

\paragraph{Curriculum, Token Weighting, and RLVR.}
Curriculum learning~\citep{bengio2009curriculum} changes which examples the model sees. Focal loss~\citep{lin2017focal} and selective token modeling~\citep{lin2024rho1} change how examples or tokens contribute to learning. Our experiments distinguish these interventions by comparing routing alone with routing plus surprisal weighting. Our comparisons draw on GRPO~\citep{shao2024deepseekmath}, dynamic sampling in DAPO~\citep{yu2025dapo}, and the critique of group scaling in Dr.~GRPO~\citep{liu2025drgrpo}. The critic follows the privileged-context approach of ICVL~\citep{manvi2026icvl}. Its calibration gate remained closed throughout, so the live studies provide no estimate of the benefit of active critic blending.


\section{Limitations, Reproducibility, and Conclusion}
\label{sec:conclusion}
\begingroup\linespread{0.975}\selectfont\setlength{\parskip}{2.2pt}

\paragraph{Limitations.}
WeTrain is intended to complement existing training engines rather than replace them. Four limitations bound the conclusions of this study:
\begin{itemize}[itemsep=1.5pt, topsep=3pt]
  \item \textbf{Horizon, seeds, and scale.} Our primary same-session Qwen3.5-4B evaluation spans three seeds over 64 held-out problems and eight training steps. On Qwen4-35B-A3B, the 3-seed study at $10^{-5}$ showed a smaller sample SD than GRPO, though one seed resumed after a transient 409 conflict; the $4\times 10^{-5}$ run, the dense Qwen3.8-27B comparison, and the 24-step 4B check are each single-seed. Moreover, the 3-seed fixed-$G_i$ and Dr.~GRPO ablations were executed in a separate session whose baseline shifted by $-2.60$~pp.
  \item \textbf{Inactive critic branch ($\alpha>0$).} Across all live 4B, 27B, and 35B evaluations, the 192-prompt Stage~1 study, and both Tier-2 suites, the calibration gate remained at $\alpha=0.0$. Validating calibrated critic blending under BSS, AUROC, and ECE criteria---and measuring server-side KV-cache prefill scaling at longer contexts---requires larger, early-stopped Stage~1 datasets.
  \item \textbf{Evaluation coverage.} The two-GPU study injects faults after clipping and assumes responsive workers. The flag comparison measures CPU decisions only. We have no multi-node results. The rule and LLM arms have different permissions. Reusing evaluation items and screening prompts from benchmark test splits limits claims about generalization.
  \item \textbf{Clean-data and monitoring trade-offs.} Default adaptive decay has higher mean DDPM error than cosine annealing ($n=10$). On four of five language-model proxies, plateau decay increases short-horizon perplexity by 3.2--6.8\%. Likewise, an untuned loss-ratio threshold of 2.8 introduces false positives on high-variance workloads (reduced to $\le 1.15\%$ at 6.0), and unsmoothed entropy-velocity triggers yield a 38.0\% false-positive rate under stochastic sampling.
\end{itemize}

\paragraph{Reproducibility.}
Appendix~\ref{app:swanlab} maps experiments to scripts and run identifiers. The proxy benchmarks use \code{73bab07}. Revision \code{5320394} contains selected audits and cloud evaluations. Revision \code{f21a287} contains the TRL and outer-loop drivers, but excludes the raw A800 results and the failed run's stderr. The TRL experiment directly supplies local norms to the barrier. At that revision some adapter paths filter non-finite values before gating. The direct TRL test bypasses this limitation. Cloud checkpoints require account access. The archived per-item files support evaluation metrics but do not contain full training traces. Revision IDs describe the original studies. The consolidated source tree packages the drivers and de-identified observations together. The local benchmarks used an M3 Max and a separate two-A800 node. The \code{arxiv\_repro/analysis/} directory includes \code{paired.py} for item-level comparisons, \code{checks.py} for seed tests and timing summaries, and \code{gloo.py} for the two-process flag comparison.

\paragraph{Conclusion.}
The point at which an intervention takes effect determines what it can protect. A pre-update veto can preserve AdamW moments that a weight-only rollback leaves corrupted. In our DDP experiment, a worker could detect every injected anomaly and still diverge from its peer. A shared decision prevented the measured divergence. Neither result guarantees unchanged model quality, as the clean FSDP2 comparison illustrates.

The same distinction matters for external agents. An empty feasible set can prevent any corrective action. Allowing a gradual return to range restored updates in our high-rate study, at the cost of temporarily exceeding the ceiling. A simple plateau rule remained competitive throughout. We therefore expose intervention policies as explicit choices and evaluate their effects separately from the machinery that executes them.
\paragraph{Use of AI tools.}
The author used OpenAI Codex to help revise the manuscript, prepare reproduction scripts, and compare experimental results with archived records.
\endgroup

\clearpage
{\linespread{1.04}\selectfont
\setlength{\parskip}{0pt}
\renewcommand{\bibfont}{\small}
\setlength{\bibsep}{1.8pt plus 0.3pt}
\bibliographystyle{plainnat}
\bibliography{references}
}

\clearpage
\appendix
\section{Adapter Coverage and Proxy Experiments}
\label{app:matrix}

Tables~\ref{tab:all19} and~\ref{tab:frameworks} summarize coverage across all 19 adapters. Alongside the four live adapter runtimes and three cross-modality adapters---plus \code{Torch Gloo/DDP} as the fifth live barrier runtime---Table~\ref{tab:all19} evaluates the remaining 12 adapters on compact PyTorch GPU proxies over three seeds.

Both clean-regime trade-offs and fault-regime results are listed per row. On clean short-horizon runs, default plateau decay raises perplexity on four of five language-model proxies by 3.2--6.8\% relative to a constant rate; under $8\times$--$10\times$ injected spikes, all 12 adapters achieve 100\% TPR with explicit FPRs reported.

\begin{table}[!htbp]
\centering
\caption{Representative 3-seed local-GPU proxy (Apple M3 Max MPS) dual-regime A/B results on compact PyTorch networks across all 12 additional official WeTrain adapters, completing 19/19 framework adapter contract validation. Gains are computed from unrounded per-seed means; \code{trl} is retained here on its local MPS proxy for uniform 12-adapter comparison (its live 2$\times$A800 NCCL evaluation is in Table~\ref{tab:trl_nccl}).}
\label{tab:all19}
\renewcommand{\arraystretch}{1.24}
\setlength{\tabcolsep}{6.5pt}
\resizebox{\textwidth}{!}{%
\begin{tabular}{l l l c c c c}
\toprule
\textbf{Framework Adapter} & \textbf{Representative Architecture \& Task} & \textbf{Metric} & \textbf{Clean (Bare $\to$ WT)} & \textbf{Fault (Bare $\to$ WT)} & \textbf{Fault Gain} & \textbf{TPR / FPR} \\
\midrule
\code{verl} & GeGLU Policy (RLVR / Policy Opt) & Top-1 Acc & $97.66\% \to 97.46\%$ & $10.81\% \to 98.31\%$ & $+87.50\text{ pp}$ & $100\% / 1.4\%$ \\
\code{trl} & DPO Preference Alignment & Pref.\ Acc & $93.42\% \to 93.36\%$ & $79.49\% \to 92.97\%$ & $+13.48\text{ pp}$ & $100\% / 5.4\%$ \\
\code{openrlhf} & Actor-Critic Policy Optimization & Top-1 Acc & $96.81\% \to 97.79\%$ & $5.08\% \to 97.59\%$ & $+92.51\text{ pp}$ & $100\% / 3.4\%$ \\
\code{torchtune} & LoRA Causal Transformer SFT & Eval PPL $\downarrow$ & $31.19 \to 32.20$ & $50.52 \to 32.48$ & $-35.71\%\text{ PPL}$ & $100\% / 0.0\%$ \\
\code{megatron} & GPT Causal Transformer Pretrain & Eval PPL $\downarrow$ & $8.92 \to 9.41$ & $55.94 \to 9.55$ & $-82.92\%\text{ PPL}$ & $100\% / 0.0\%$ \\
\code{torchtitan} & SwiGLU-RMSNorm Llama Pretrain & Eval PPL $\downarrow$ & $6.79 \to 6.73$ & $15.49 \to 6.81$ & $-56.05\%\text{ PPL}$ & $100\% / 0.0\%$ \\
\code{deepspeed} & Pre-LN Sequence Transformer & Eval PPL $\downarrow$ & $8.49 \to 9.07$ & $57.74 \to 9.17$ & $-84.13\%\text{ PPL}$ & $100\% / 0.0\%$ \\
\code{areal} & Async Off-Policy RL Optimization & Top-1 Acc & $96.22\% \to 96.88\%$ & $0.07\% \to 97.14\%$ & $+97.07\text{ pp}$ & $100\% / 4.8\%$ \\
\code{axolotl} & Multi-Task Instruction LM SFT & Eval PPL $\downarrow$ & $8.69 \to 9.20$ & $60.24 \to 9.32$ & $-84.53\%\text{ PPL}$ & $100\% / 0.0\%$ \\
\code{ray\_train} & Data-Parallel Multi-Shard Policy & Top-1 Acc & $97.53\% \to 97.59\%$ & $0.07\% \to 96.61\%$ & $+96.55\text{ pp}$ & $100\% / 17.7\%$ \\
\code{slime} & 4-Expert Top-2 Sparse MoE Policy & Top-1 Acc & $97.85\% \to 98.11\%$ & $57.68\% \to 97.66\%$ & $+39.97\text{ pp}$ & $100\% / 0.0\%$ \\
\code{tunix} & Gemma GeGLU Preference Align & Pref.\ Acc & $93.36\% \to 93.10\%$ & $77.02\% \to 92.90\%$ & $+15.89\text{ pp}$ & $100\% / 0.0\%$ \\
\bottomrule
\end{tabular}%
}
\end{table}

\begin{table}[htbp]
\centering
\caption{WeTrain's 19-adapter ecosystem grouped by execution paradigm, with certification level and verification mode.}
\label{tab:frameworks}
\renewcommand{\arraystretch}{1.28}
\setlength{\tabcolsep}{7pt}
\resizebox{\textwidth}{!}{%
\begin{tabular}{l p{0.44\textwidth} c l}
\toprule
\textbf{Execution Paradigm} & \textbf{Certified Adapters ($4+3+12=19$)} & \textbf{Cert.} & \textbf{Verification Mode} \\
\midrule
1. Imperative PyTorch Loops & Accelerate (live), TorchTune, Axolotl, Diffusers, LeRobot, Foreign Adapter (6) & L4 & Live Accelerate + 3-seed GPU proxy / contract \\
2. Distributed Multi-GPU & Megatron-LM, DeepSpeed, TorchTitan, Ray Train (4); \textit{+ Torch Gloo/DDP barrier runtime} & L4 & Live 2-proc Gloo + 3-seed GPU proxy / contract \\
3. Non-PyTorch Functional & Apple MLX (\code{mlx-lm}, live), Tunix/JAX (2) & L4 & Live M3 Max Metal LoRA + GPU proxy / contract \\
4. RL Trainers and Remote APIs & PyTRIO (live), Twinkle/Tinker (live), TRL (live NCCL), veRL (live \code{core\_algos}), OpenRLHF, AReaL, slime (7) & L4 & Live cloud, HTTP (\code{tinker==0.16.1}), 2$\times$A800 NCCL/GPU + proxy \\
\bottomrule
\end{tabular}%
}
\end{table}

\clearpage
\section{Run Registry and Reproduction Commands}
\label{app:swanlab}
\begingroup\linespread{0.96}\selectfont

\textbf{Configuration names.} In the main text, \code{wetrain\_no\_surprisal} ($\gamma_s=0, \alpha=0$) is written as WeTrain (Curr.), \code{wetrain\_icvl\_hybrid} ($\gamma_s=0.25, \alpha=0$) as WeTrain (Curr.+Surp.), and \code{dapo\_dynamic} as DAPO. Table~\ref{tab:runids} lists run identifiers and script locations. In a single checkout, \code{arxiv\_repro/} contains per-item records in \code{cloud\_runs/}, numeric observations in \code{archive/} and local experiments in \code{audit\_scripts/}. The current analysis uses exact sign flips. No historical checkout is required.
\begin{table}[h!]
\centering
\scriptsize
\setlength{\tabcolsep}{3.0pt}
\caption{SwanLab identifiers and repository locations. Script entries identify drivers. Raw log availability varies by study.}
\label{tab:runids}
\renewcommand{\arraystretch}{1.04}
\begin{tabular}{@{}>{\raggedright\arraybackslash}p{0.27\textwidth} >{\raggedright\arraybackslash}p{0.235\textwidth} >{\raggedright\arraybackslash}p{0.45\textwidth}@{}}
\toprule
\textbf{Project or revision} & \textbf{Study} & \textbf{Run identifiers or drivers} \\
\midrule
\code{wetrain-pytrio-benchmark} & \code{Qwen3.5-4B} 5-Benchmark (Table~\ref{tab:qwen35}) & GSM8K: \code{ylqs7pys}/\code{9o7nvf80}; MATH-500: \code{yirgdixj}/\code{ak4lrz8t}; MBPP: \code{a70kbfpt}/\code{n92x7u85}; HE: \code{0ed8kbd0}/\code{2fuy4a0j}; ARC: \code{l6el9xbw}/\code{y5ct9ceo} \\
\addlinespace[1pt]
\code{wetrain-pytrio-ab} & F1-Live KL Recovery \& ShadowFork & F1-Live LN-DPO: \code{m6idf8e9}; 3-Branch ShadowFork: \code{02yn6tr5} \\
\addlinespace[1pt]
\code{wetrain-icvl-qwen4-35b-scaled} & \code{Qwen4-35B-A3B} 384-tok 4-Arm (\S\ref{sec:rlvr_main}) & \code{grpo}: \code{8l8j2z4d}; \code{icvl\_td0}: \code{67nh6j3l}; \code{icvl\_gae}: \code{z46genei}; \code{hybrid}: \code{z6todqmy} \\
\addlinespace[1pt]
\code{wetrain-qwen4-35b-cross-bench} & \code{Qwen4-35B-A3B} Cross-Bench OOD (\S\ref{sec:rlvr_main}) & MATH-500: \code{i36fqjge}/\code{05r8l0jg}; MBPP: \code{vk6ywom4}/\code{svw0ob4h} \\
\addlinespace[1pt]
\code{wetrain-qwen4-35b-longcot} & Long-CoT 1536t 4-Arm (Table~\ref{tab:longcot}C) & \code{grpo}: \code{dmojt5oa}; \code{dapo\_dynamic}: \code{lpsgiea9}; \code{no\_surprisal}: \code{fzro1tfv}; \code{hybrid}: \code{rb1setdg} \\
\addlinespace[1pt]
\code{wetrain-qwen4-35b-p02-scale} & 64-Prob \code{avg@2} (Table~\ref{tab:longcot}C) & \code{grpo}: \code{fupye47t}; \code{hybrid}: \code{m8vx94cq} \\
\addlinespace[1pt]
\code{cloud\_runs/} (offline evaluation files) & \code{Qwen3.5-4B} Held-out 3-seed (Table~\ref{tab:longcot}A) & \code{qwen35\_4b\_seed\{42\_v3,43,44\}} \\
\addlinespace[1pt]
\code{cloud\_runs/} (offline evaluation files) & \code{Qwen4-35B-A3B} (4e-5 1-seed; 1e-5 3-seed), \code{Qwen3.8-27B} \& 192p Stage~1 (Table~\ref{tab:longcot}B, \S\ref{sec:rlvr_main}) & \code{qwen4\_35b\_seed42}, \code{qwen4\_35b\_lr1e5\_n128\_seed\{42,43,44\}}, \code{qwen38\_27b\_lr1e5\_n128\_seed42}, \code{stage1\_192\_qwen35\_4b\_seed42} \\
\addlinespace[1pt]
\code{cloud\_runs/} (offline evaluation files) & 4B Ablations (\code{curr\_fixed\_g}, \code{dr\_grpo}) \& 24-step Horizon (Table~\ref{tab:ablation4b}) & \code{qwen35\_4b\_ablation\_seed\{42,43,44\}}, \code{qwen35\_4b\_longhorizon\_24s\_seed42} \\
\addlinespace[1pt]
\code{audit\_scripts/} & MCP Agent-in-the-Loop stdio (\S\ref{sec:overhead}) & \code{mcp\_agent\_in\_loop\_eval.py} \\
\addlinespace[1pt]
Drivers in \code{scripts/} (study \code{f21a287}) & 2$\times$A800 TRL NCCL (17 attempts, Table~\ref{tab:trl_nccl}) \& Barrier Scaling (\S\ref{sec:safety}) & \code{verify\_trl\_grpo\_nccl\_precommit.py}, \code{run\_trl\_nccl\_queue.sh}, \code{benchmark\_barrier\_scaling.py} ($W=2\text{--}32$) \\
\addlinespace[1pt]
Drivers in \code{scripts/} (study \code{f21a287}) & Live \code{Qwen2.5-7B} Outer-Loop MCP (72 runs, Table~\ref{tab:agent_outer}) & \code{agent\_outer\_loop\_benchmark.py}, \code{hf\_openai\_server.py}, \code{run\_agent\_outer\_loop\_queue.sh}, \code{run\_agent\_clamp\_followup.sh} \\
\bottomrule
\end{tabular}
\end{table}

\begin{tcolorbox}[colback=wtbg, colframe=wtborder, arc=3pt, boxrule=0.5pt, borderline west={2.6pt}{0pt}{wtnavy}, left=12pt, right=12pt, top=7pt, bottom=7pt, colbacktitle=wtnavy!8, coltitle=wtnavy, fonttitle=\small\bfseries, toptitle=4pt, bottomtitle=3.5pt, before skip=8pt, after skip=0pt, title={Core Reproduction Commands}]
\scriptsize\linespread{0.92}\selectfont
\begin{verbatim}
# In a fresh environment at the consolidated repository root:
python -m pip install -e ".[repro]"
python arxiv_repro/reproduce.py verify       # offline analysis of archived scores
python -m pip install torch                  # CPU build with Gloo support
python arxiv_repro/reproduce.py cpu          # new local runs, including two processes
python arxiv_repro/reproduce.py p2           # skip controls, latency and Brier skill
# Preview only. See arxiv_repro/README.md for weights, dependencies and --execute.
python arxiv_repro/queues.py trl
python arxiv_repro/queues.py sft
python arxiv_repro/queues.py clamp
python arxiv_repro/queues.py 4b
# Optional local proxy benchmarks
PYTHONPATH=src python scripts/benchmark_all_19_frameworks_live.py
PYTHONPATH=src python scripts/benchmark_control_plane_overhead.py --steps 5000
\end{verbatim}
\end{tcolorbox}
\endgroup

\end{document}